\documentclass{article} 
\makeatletter

\usepackage{eso-pic} 
\RequirePackage{fancyhdr}
\RequirePackage{natbib}

\setcitestyle{authoryear,round,citesep={;},aysep={,},yysep={;}}

\newif\ificlrfinal
\iclrfinalfalse
\def\iclrfinalcopy{\iclrfinaltrue}
\font\iclrtenhv  = phvb at 8pt

\def\addcontentsline#1#2#3{}

\def\maketitle{\par
\begingroup
   \def\thefootnote{\fnsymbol{footnote}}
   \def\@makefnmark{\hbox to 0pt{$^{\@thefnmark}$\hss}} 
   \long\def\@makefntext##1{\parindent 1em\noindent
                            \hbox to1.8em{\hss $\m@th ^{\@thefnmark}$}##1}
   \@maketitle \@thanks
\endgroup
\setcounter{footnote}{0}
\let\maketitle\relax \let\@maketitle\relax
\gdef\@thanks{}\gdef\@author{}\gdef\@title{}\let\thanks\relax}

\usepackage{fancyhdr}
\def\@maketitle{\vbox{\hsize\textwidth
{\LARGE\sc \@title\par}
\ificlrfinal
    \lhead{Published as a conference paper at ICLR 2027}
    \def\And{\end{tabular}\hfil\linebreak[0]\hfil
            \begin{tabular}[t]{l}\bf\rule{\z@}{24pt}\ignorespaces}%
  \def\AND{\end{tabular}\hfil\linebreak[4]\hfil
            \begin{tabular}[t]{l}\bf\rule{\z@}{24pt}\ignorespaces}%
    \begin{tabular}[t]{l}\bf\rule{\z@}{24pt}\@author\end{tabular}%
\else
       \lhead{Under review as a conference paper at ICLR 2027}
   \def\And{\end{tabular}\hfil\linebreak[0]\hfil
            \begin{tabular}[t]{l}\bf\rule{\z@}{24pt}\ignorespaces}%
  \def\AND{\end{tabular}\hfil\linebreak[4]\hfil
            \begin{tabular}[t]{l}\bf\rule{\z@}{24pt}\ignorespaces}%
    \begin{tabular}[t]{l}\bf\rule{\z@}{24pt}Anonymous authors\\Paper under double-blind review\end{tabular}%
\fi
\vskip 0.3in minus 0.1in}}

\renewenvironment{abstract}{\vskip.075in\centerline{\large\sc
Abstract}\vspace{0.5ex}\begin{quote}}{\par\end{quote}\vskip 1ex}

\def\section{\@startsection {section}{1}{\z@}{-2.0ex plus
    -0.5ex minus -.2ex}{1.5ex plus 0.3ex
minus0.2ex}{\large\sc\raggedright}}

\def\subsection{\@startsection{subsection}{2}{\z@}{-1.8ex plus
-0.5ex minus -.2ex}{0.8ex plus .2ex}{\normalsize\sc\raggedright}}
\def\subsubsection{\@startsection{subsubsection}{3}{\z@}{-1.5ex
plus      -0.5ex minus -.2ex}{0.5ex plus
.2ex}{\normalsize\sc\raggedright}}
\def\paragraph{\@startsection{paragraph}{4}{\z@}{1.5ex plus
0.5ex minus .2ex}{-1em}{\normalsize\bf}}
\def\subparagraph{\@startsection{subparagraph}{5}{\z@}{1.5ex plus
  0.5ex minus .2ex}{-1em}{\normalsize\sc}}

\skip\footins 9pt plus 4pt minus 2pt
\def\footnoterule{\kern-3pt \hrule width 12pc \kern 2.6pt }
\leftmargini\leftmargin \leftmarginii 2em
\def\@listi{\leftmargin\leftmargini}
\def\@listii{\leftmargin\leftmarginii
   \labelwidth\leftmarginii\advance\labelwidth-\labelsep
   \topsep 2pt plus 1pt minus 0.5pt
   \parsep 1pt plus 0.5pt minus 0.5pt
   \itemsep \parsep}
\def\@listiii{\leftmargin\leftmarginiii
    \labelwidth\leftmarginiii\advance\labelwidth-\labelsep
    \topsep 1pt plus 0.5pt minus 0.5pt
    \parsep \z@ \partopsep 0.5pt plus 0pt minus 0.5pt
    \itemsep \topsep}
\def\@listiv{\leftmargin\leftmarginiv
     \labelwidth\leftmarginiv\advance\labelwidth-\labelsep}
\def\@listv{\leftmargin\leftmarginv
     \labelwidth\leftmarginv\advance\labelwidth-\labelsep}
\def\@listvi{\leftmargin\leftmarginvi
     \labelwidth\leftmarginvi\advance\labelwidth-\labelsep}

\belowdisplayskip \abovedisplayskip
\def\normalsize{\@setsize\normalsize{11pt}\xpt\@xpt}
\def\small{\@setsize\small{10pt}\ixpt\@ixpt}
\def\footnotesize{\@setsize\footnotesize{10pt}\ixpt\@ixpt}
\def\scriptsize{\@setsize\scriptsize{8pt}\viipt\@viipt}
\def\tiny{\@setsize\tiny{7pt}\vipt\@vipt}
\def\large{\@setsize\large{14pt}\xiipt\@xiipt}
\def\Large{\@setsize\Large{16pt}\xivpt\@xivpt}
\def\LARGE{\@setsize\LARGE{20pt}\xviipt\@xviipt}
\def\huge{\@setsize\huge{23pt}\xxpt\@xxpt}
\def\Huge{\@setsize\Huge{28pt}\xxvpt\@xxvpt}

\makeatletter
\newbox\iclrrulerbox
\newcount\iclrrulercount
\newdimen\iclrruleroffset
\newdimen\cv@lineheight
\newdimen\cv@boxheight
\newbox\cv@tmpbox
\newcount\cv@refno
\newcount\cv@tot
\newcount\cv@tmpc@ \newcount\cv@tmpc
\def\fillzeros[#1]#2{\cv@tmpc@=#2\relax\ifnum\cv@tmpc@<0\cv@tmpc@=-\cv@tmpc@\fi
\cv@tmpc=1 %
\loop\ifnum\cv@tmpc@<10 \else \divide\cv@tmpc@ by 10 \advance\cv@tmpc by 1 \fi
   \ifnum\cv@tmpc@=10\relax\cv@tmpc@=11\relax\fi \ifnum\cv@tmpc@>10 \repeat
\ifnum#2<0\advance\cv@tmpc1\relax-\fi
\loop\ifnum\cv@tmpc<#1\relax0\advance\cv@tmpc1\relax\fi \ifnum\cv@tmpc<#1 \repeat
\cv@tmpc@=#2\relax\ifnum\cv@tmpc@<0\cv@tmpc@=-\cv@tmpc@\fi \relax\the\cv@tmpc@}%
\def\makevruler[#1][#2][#3][#4][#5]{\begingroup\offinterlineskip
\textheight=#5\vbadness=10000\vfuzz=120ex\overfullrule=0pt%
\global\setbox\iclrrulerbox=\vbox to \textheight{%
{\parskip=0pt\hfuzz=150em\cv@boxheight=\textheight
\cv@lineheight=#1\global\iclrrulercount=#2%
\cv@tot\cv@boxheight\divide\cv@tot\cv@lineheight\advance\cv@tot2%
\cv@refno1\vskip-\cv@lineheight\vskip1ex%
\loop\setbox\cv@tmpbox=\hbox to0cm{{\iclrtenhv\hfil\fillzeros[#4]\iclrrulercount}}%
\ht\cv@tmpbox\cv@lineheight\dp\cv@tmpbox0pt\box\cv@tmpbox\break
\advance\cv@refno1\global\advance\iclrrulercount#3\relax
\ifnum\cv@refno<\cv@tot\repeat}}\endgroup}%
\makeatother

\def\iclrruler#1{\makevruler[12pt][#1][1][3][0.993\textheight]\usebox{\iclrrulerbox}}
\AddToShipoutPicture{%
\ificlrfinal\else
\iclrruleroffset=\textheight
\advance\iclrruleroffset by -3.7pt
  \color[rgb]{.7,.7,.7}
  \AtTextUpperLeft{%
    \put(\LenToUnit{-35pt},\LenToUnit{-\iclrruleroffset}){
      \iclrruler{\iclrrulercount}}
  }
\fi
}

\makeatother
\usepackage{times}

\usepackage{amsmath,amsfonts,bm}

\def\eqref#1{equation~\ref{#1}}

\def\1{\bm{1}}

\DeclareMathAlphabet{\mathsfit}{\encodingdefault}{\sfdefault}{m}{sl}
\SetMathAlphabet{\mathsfit}{bold}{\encodingdefault}{\sfdefault}{bx}{n}

\usepackage{hyperref}
\usepackage{url}
\usepackage{booktabs}
\usepackage{array}
\usepackage{graphicx}
\usepackage{amsmath}
\usepackage{amssymb}
\usepackage{xcolor}
\usepackage{colortbl}
\usepackage{multirow}
\usepackage{algorithm}
\usepackage{algpseudocode}
\usepackage{subcaption}
\usepackage{tikz}
\usepackage{colortbl}
\usepackage{booktabs,multirow,graphicx}
\definecolor{oursbg}{RGB}{232,240,250}

\usetikzlibrary{arrows.meta,positioning,calc,decorations.pathreplacing}
\definecolor{OursFill}{HTML}{FDE3D2}
\definecolor{OursEdge}{HTML}{D55E00}
\definecolor{Spill}{HTML}{E8A0A0}

\graphicspath{{figures/}}
\fancypagestyle{firstpagestyle}{%
  \fancyhf{}
  \fancyhead[L]{\includegraphics[height=0.66cm]{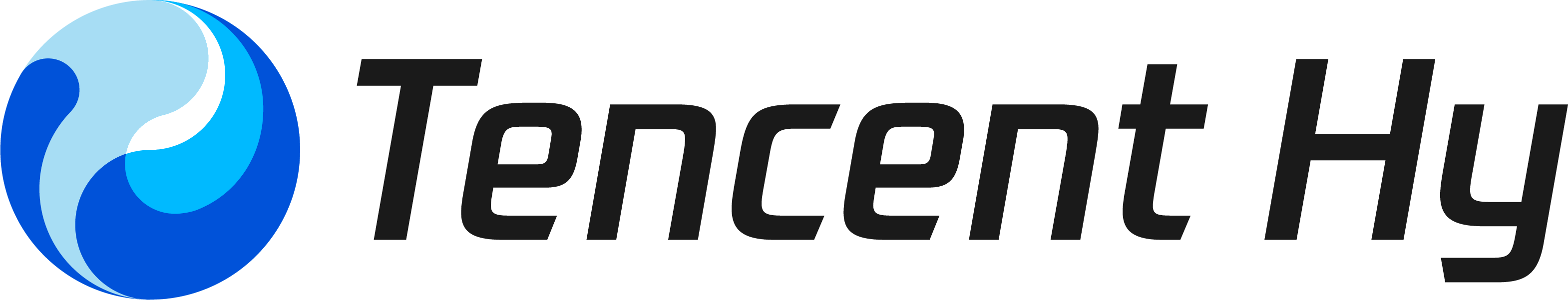}}
  \fancyfoot[C]{\thepage}
  \renewcommand{\headrulewidth}{0.8pt}
  \renewcommand{\footrulewidth}{0pt}
}

\title{GroupIndex: Accelerating Sparse Attention via Learned Cross-Query Indexing}

\author{%
    \parbox[t]{\dimexpr\textwidth-2\tabcolsep\relax}{%
        \centering\normalfont
        \textbf{Hong Liu, Junhan Shi, Lin Niu, Yi Su, Yuan Cheng,
        Guanghua Yu\thanks{Corresponding author.}, Jianchen Zhu}\\[8pt]
        Tencent \\[3pt]
        \texttt{lucayu@tencent.com}, \texttt{irisxliu@tencent.com}
    }%
}
\iclrfinalcopy
\begin{document}
\maketitle
\pagestyle{plain}

\thispagestyle{firstpagestyle}

\begin{abstract}
DeepSeek Sparse Attention (DSA) makes attention cheap by keeping only a few keys per
query, but its lightweight indexer still scans the whole prefix for every query, and
this scan comes to dominate long-context prefill. Existing accelerators reuse selections
across layers, activate fewer indexer heads or filter key blocks. Sharing across layers
and heads is capped by the fixed numbers of indexer layers and heads, and accuracy grows
harder to keep as it nears that cap. Filtering key blocks instead trades the resolution of
their summaries against recall. Sharing one scan across neighboring queries has no such
fixed cap, since how many can share depends on their similarity and on context length.
Existing query-group indexing, however, averages the queries of each group and loses
accuracy as the group widens. We show that this width limit is representational rather
than a matter of capacity. A shared scan must keep every key that any member selects,
which calls for the maximum of the members' scores, whereas averaging their queries
dilutes each member's own needs and loses keys that are important to individual members.
We introduce \textbf{GroupIndex}, which jointly learns
head-wise query aggregation and scoring projections in a Surrogate Indexer, and applies
hardware-aware layer specialization to select each layer's query-group width and
candidate budget. It indexes each query group with one scan whose surrogate query is
learned rather than averaged. Training targets the group's selection union, uses the
native indexer's own selections as labels, and runs offline on activations cached once,
without loading the backbone. At inference the Surrogate Indexer runs as a sidecar ahead
of the native indexer and proposes candidates for each group, among which the native
indexer still makes each query's final selection. On DeepSeek-V4-Flash, GroupIndex
matches the dense indexer's accuracy on LongBench-v2, LongMemEval and RULER from 64K to
1M tokens, and at 1M tokens it speeds up the indexer up to 15.7$\times$ and end-to-end
prefill up to 1.92$\times$.
\end{abstract}

%
%

\begin{figure}[h]
\vspace{-0.3cm}
\centering
\includegraphics[width=0.85\textwidth]{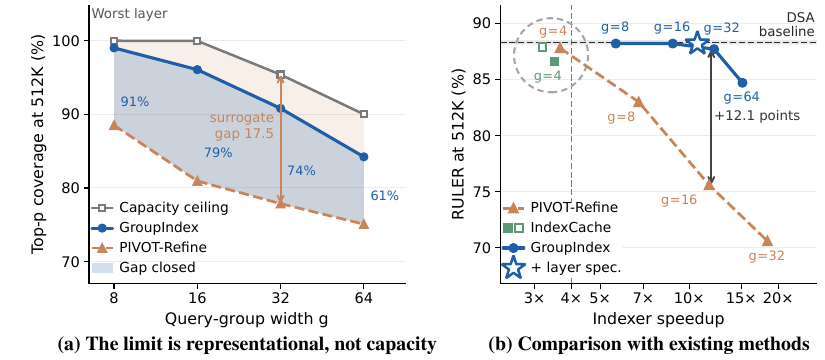}
\vspace{-0.1cm}
\caption{\textbf{GroupIndex closes most of the surrogate gap limiting cross-query sharing.} \textbf{(a)} GroupIndex stays near the capacity ceiling as groups widen, unlike mean-pooled PIVOT-Refine, and \textbf{(b)} it keeps dense-level RULER accuracy up to about 11$\times$ indexer speedup, whereas PIVOT-Refine degrades with wider groups, as does IndexCache.}
\label{fig:teaser}
\end{figure}

\section{Introduction}
\label{sec:intro}

Long context windows are now standard in large language models such as
GPT-5.5~\citep{gpt55}, Claude Opus~4.7~\citep{claudeopus47}, Gemini~3~\citep{gemini3},
Qwen3.5~\citep{qwen35}, GLM-5~\citep{glm5} and DeepSeek-V3.2~\citep{deepseek_v32}, and
prefill bears most of the quadratic cost of attention~\citep{transformer}. DeepSeek
Sparse Attention (DSA) removes much of this cost by letting a lightweight indexer pick
the top-$k$ keys for each query, which cuts core attention over a $T$-token prompt from
$O(T^2)$ to $O(Tk)$~\citep{deepseek_v32}. Yet the quadratic term does not disappear but
moves into the indexer, which still scores every preceding key for every query.
DeepSeek-V4-Flash inherits this design in Compressed Sparse Attention
(CSA)~\citep{deepseek_v4}, whose compression shrinks each scan only by a constant
factor, so indexing still costs $\Theta(T^2)$ and takes about 63\% of prefill FLOPs at
one million tokens.

Prior work shrinks this indexing cost along three axes, each bounded in its own way.
IndexCache reuses selections across layers~\citep{indexcache}, MISA activates a
query-dependent subset of indexer heads~\citep{misa}, and HISA filters key blocks before
native refinement~\citep{hisa}. On the layer and head axes, sharing is capped by the fixed
numbers of indexer layers and heads, and accuracy grows harder to keep as it nears that
cap. The key axis trades the resolution of its block summaries against refinement cost
and recall. None of them changes the fact that every query searches the prefix on its
own. Nearby queries select heavily overlapping keys~\citep{pivot}, so one scan shared
across a group of queries can amortize that repeated search. How wide the group can be
depends on how similar the queries are and on the context length rather than on a fixed
layer or head count, which gives the query axis a higher ceiling for amortization.

Reaching that ceiling requires one representation to stand in for a whole group, and
PIVOT-Refine pools nearby queries into a surrogate query whose candidates the native
indexer refines per query~\citep{pivot}. Its accuracy falls as the group widens, but the
cause is the shared representation rather than the candidate budget
(Figure~\ref{fig:teaser}a). In the hardest layer at 512K, a group of 32 queries loses
under five points of top-$p$ coverage to the finite budget, yet the mean-pooled
surrogate falls 17.5 points below that ceiling, a shortfall that grows with context
length and that we call the \textbf{surrogate gap}. A shared scan must keep every key
that any member selects, which calls for the maximum of the members' scores, whereas
pooling averages their queries and dilutes the keys that only a few members need. A
larger budget admits more keys without ranking these higher, and no fixed pooling rule
escapes the dilution, as max pooling even falls below the mean (\S\ref{sec:exp-abl}).
The surrogate query should therefore be learned toward the union, with the group width
chosen per layer, since layers differ widely in how much sharing they tolerate.

We introduce \textbf{GroupIndex}, which jointly learns head-wise query aggregation and scoring
projections in a Surrogate Indexer, and applies hardware-aware layer specialization to
select each layer's query-group width and candidate budget. It indexes each group of
queries with a single scan and, in place of PIVOT's training-free pooling, learns the
surrogate query used in that scan. The scoring projections form each position's query and
gate, and the head-wise query aggregation mixes the positions with separate learned
weights for every head, so the shared score can follow keys that only some members want.
At inference the Surrogate Indexer runs as a sidecar ahead of the native indexer. It
proposes shared candidates for each group, inside which the native indexer still makes
each query's final selection, so the rest of the model sees the native interface.
Training targets the group's selection union, takes its labels from the native indexer's
own selections and runs offline on cached activations without loading the backbone.
Hardware-aware layer specialization then sets the group width and candidate budget of
each layer from kernel latency profiled on the target GPU. We summarize our contributions as follows.
\begin{itemize}
\item \textbf{GroupIndex.} We propose GroupIndex, whose learnable Surrogate Indexer
replaces the pooled surrogate that limits prior query-sharing methods.
It learns head-wise query aggregation and scoring projections jointly toward the members'
selection union. One scan with
this learned surrogate query serves a whole group of $g$ queries, so the group's indexing
cost falls from $O(gT)$ toward $O(T)$. The sidecar adds about
0.095\% of the backbone's parameters, leaves each final selection to the native indexer,
and trains offline on cached native selections without loading the backbone.
\item \textbf{Hardware-aware layer specialization.} We fold sharing granularity and
hardware cost into one decision. Subject to each layer's own coverage floor, GroupIndex
picks the group width and candidate budget with the lowest profiled kernel latency,
turning cross-layer heterogeneity directly into speed. Under the 96\%
floor of Table~\ref{tab:main}, this lifts the indexing speedup from
7.31$\times$ for the fastest uniform plan that meets it to 10.66$\times$.
\item \textbf{Results.} On DeepSeek-V4-Flash, GroupIndex matches the native dense indexer
on LongBench-v2, LongMemEval and RULER from 64K to 1M tokens, while cutting indexing latency by roughly 15.7$\times$ and
prefill latency by up to 1.92$\times$ at 1M tokens.
\end{itemize}

%
%

\section{Related Work}
\label{sec:related}

\textbf{Sparse attention and its indexer.}
Block-sparse attention keeps or drops contiguous key blocks, with patterns that are
fixed~\citep{sparsetransformer,longformer,bigbird,streamingllm}, estimated per
input~\citep{minference,xattention,spargeattn,proxyattn,stem} or learned~\citep{seerattention,nsa,moba}.
Token-level selection in DSA~\citep{deepseek_v32} and DeepSeek-V4-Flash~\citep{deepseek_v4}
avoids the coarseness of blocks, but its indexer scans the prefix for every query.
IndexCache~\citep{indexcache}, MISA~\citep{misa} and HISA~\citep{hisa} shrink that scan
across layers, heads and key blocks. Sharing across layers and heads is capped by the
architecture and loses accuracy more readily near that cap, since distant layers select
different keys and the indexer relies on the diversity of its heads. HISA's block summaries
dilute their keys as blocks grow, and every query still searches the prefix on its own.

\textbf{Sharing across queries.}
Sharing one scan across neighboring queries removes this repetition. PIVOT~\citep{pivot}
averages each group's queries into one surrogate query and attributes its accuracy loss
beyond groups of four to the union outgrowing the budget, which O3
(\S\ref{sec:prelim-obs}) traces instead to the mean-pooled query. LSA~\citep{flashmemory}
shares selections across decode steps and already trains on their union. These methods,
and the query-block selections of MInference and SeerAttention, fix how positions are
combined. DefensiveKV~\citep{defensivekv} replaces such a mean by a maximum, but takes
it after scoring every query, $g$ scans per group, so it serves here as a reference.
Quest~\citep{quest} selects candidates by an upper bound on the scores, built from the
per-channel extremes of a key page, and the same box can be built per head over a group's
queries. GroupIndex instead learns the combination with its head-wise query
aggregation, jointly with the scoring projections, targeting the union's ranking
rather than a bound that every member must satisfy (Appendix~\ref{app:abl-pooling}).

\textbf{Learning the selector.}
Learning a selector on a frozen backbone is itself common, as in SeerAttention,
VSPrefill~\citep{vsprefill}, SparDA~\citep{sparda}, LISA~\citep{lisa} and LSA, mostly by
matching an attention or selector distribution. GroupIndex keeps the frozen backbone but
supervises only whether each key belongs to the selection union, with a pointwise BCE
(\S\ref{sec:method-train}).

\textbf{Budget allocation.}
PyramidKV~\citep{pyramidkv}, MoA~\citep{moa} and DuoAttention~\citep{duoattention}
divide a key-side budget among layers or heads under a global constraint, while
FlexPrefill~\citep{flexprefill}, VSPrefill and Twilight~\citep{twilight} adapt budgets
per input until a cumulative-attention threshold is met. Hardware-aware layer
specialization adds the query-side group width, chosen jointly with the candidate budget
under a per-layer coverage floor that plays the role of that threshold. With no global
budget to share, each layer's choice is exact and independent, so the plan is solved
once offline against latency profiled on the target GPU (\S\ref{sec:method-spec}).

\section{Preliminary}
\label{sec:prelim}

\subsection{Background and setup}
\label{sec:prelim-background}
\label{sec:prelim-setup}

\textbf{Sparse attention with a lightning indexer.}
DeepSeek Sparse Attention (DSA)~\citep{deepseek_v32} lets each query attend to only a
few tokens. A lightweight \emph{lightning indexer} scores every preceding token $s$
against the current query token $t$,
\begin{equation}
I_{t,s}=\sum_{h=1}^{H^{I}} w^{I}_{t,h}\cdot\operatorname{ReLU}\!\big(\mathbf q^{I}_{t,h}\cdot \mathbf k^{I}_{s}\big),
\qquad
\mathcal S_t=\{\,s\mid I_{t,s}\in\operatorname{Top\text{-}}k(I_{t,:})\,\},
\label{eq:indexer}
\end{equation}
where $\mathbf q^{I}_{t,h}$, $\mathbf k^{I}_{s}$ and $w^{I}_{t,h}$ are the indexer's
per-head query, key and weight over $H^{I}$ heads, and attention runs only over
$\mathcal S_t$, the indexer's sole link to the rest of the model. This work targets the
21 Compressed Sparse Attention (CSA) layers of DeepSeek-V4-Flash~\citep{deepseek_v4},
whose indexers score compressed keys $\mathbf k^{I\text{Comp}}_{s}$ and keep a top-$k$
set $\mathcal T_t\equiv\mathcal S_t$ of $k{=}512$ keys per query.

\textbf{Sharing one scan.}
Every query still scans the whole prefix, so we let a group $G$ of
$g$ native top-$k$ selections share one scan, taken either at $g$ neighboring query
positions in one layer (the \emph{query axis}) or at one position across $g$
neighboring layers (the \emph{layer axis}). With $\mathcal T_j$ the
native top-$k$ set of member $j$, the group's \textbf{selection union} is
$U=\bigcup_{j\in G}\mathcal T_j$. A \emph{shared scan} scores the prefix once and
proposes a candidate set $A$ of at most $c$ keys, the \emph{candidate budget}, inside
which the native indexer selects each member's top-$k$. The \textbf{union inflation
ratio} $\rho=|U|/k\in[1,g]$ measures how far the members disagree, and a budget holds
the union exactly when $\rho\le c/k$.

\textbf{Coverage and capacity ceiling.}
Two measures, averaged over the members, quantify how much of the native selection a
candidate set $A$ preserves,
\begin{equation}
\mathrm{cov}_{p}(A)=\frac{1}{g}\sum_{j\in G}\frac{\sum_{n\in A\cap \mathcal T_j}p_j(n)}{\sum_{n\in \mathcal T_j}p_j(n)},
\qquad\qquad
\mathrm{cov}_{k}(A)=\frac{1}{g}\sum_{j\in G}\frac{|A\cap \mathcal T_j|}{|\mathcal T_j|}.
\label{eq:coverage}
\end{equation}
Top-$p$ coverage, written $R(A)\equiv\mathrm{cov}_{p}(A)$, is the primary measure
because weighting each selected key by its native indexer mass
$p_j(n)=\mathrm{softmax}(I_{j,\cdot})_n$ tracks more closely what attention loses. The
stricter top-$k$ coverage, which counts keys equally, serves as a secondary check. The
\textbf{capacity ceiling} $R^\star(c)$, the coverage of a union oracle that keeps as
much of $U$ as a budget of $c$ allows, equals 1 when $c\ge|U|$ and can only overstate
the loss that the budget forces.

\subsection{Observations}
\label{sec:prelim-obs}

\begin{figure}[t]
\centering
\includegraphics[width=\textwidth]{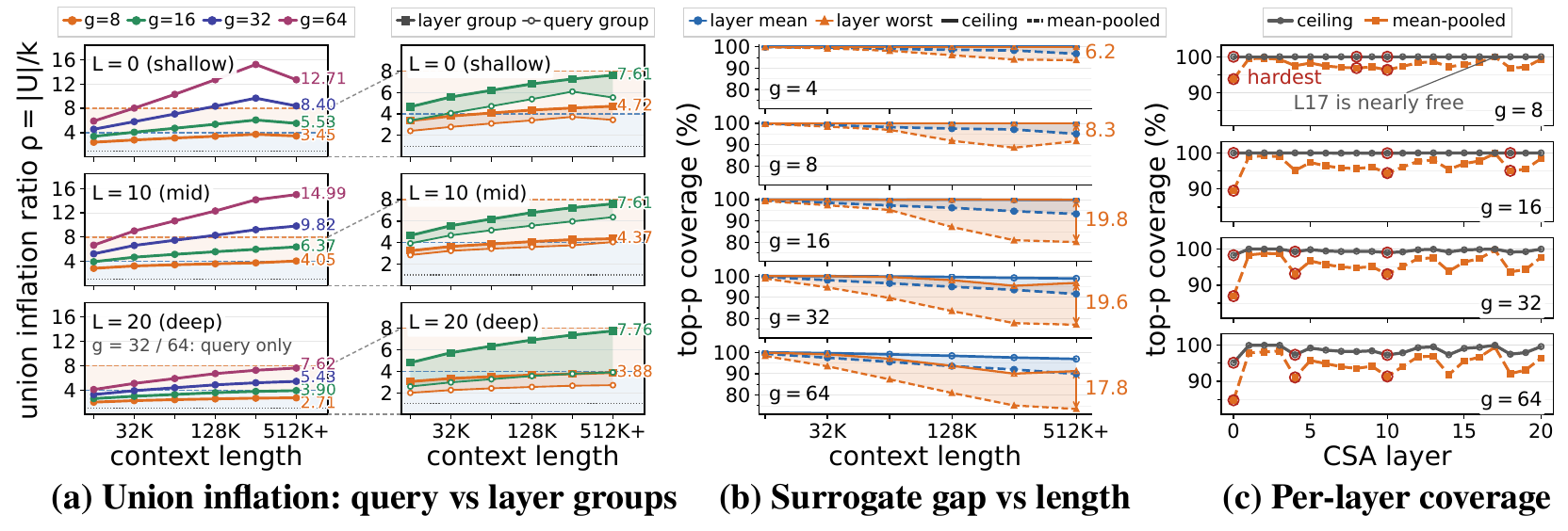}
\caption{\textbf{Nearby queries overlap heavily, yet mean pooling, not the budget, limits
sharing.}
\textbf{(a)} Union inflation of query and layer groups.
\textbf{(b)} Surrogate gap.
\textbf{(c)} Per-layer coverage.}
\label{fig:motivation}
\vspace{-0.3cm}
\end{figure}

\textbf{O1: The redundancy is real, and the query axis exploits it better than the layer axis.}
Sharing pays only if members largely agree, keeping $\rho$ far below its worst case $g$.
Along the query axis they do, and $\rho$ grows so much more slowly than $g$ that a
budget of $c=4096$ holds the union of up to 16 queries at every length shown
(Figure~\ref{fig:motivation}a, left). The layer axis costs more, with a larger $\rho$ at
every matched size, length and layer shown (Figure~\ref{fig:motivation}a, right). A
layer group also spans at most the 21 CSA layers, and sharing near that cap carries a
high risk of accuracy loss. A query group faces no such cap, since its query pool grows
with the prompt, along with the cost that sharing amortizes.

\textbf{O2: Sharing need not erase individual selection.}
At $c=k$ the group is forced onto one shared top-$k$ that discards the members' own
selections, the route of PIVOT-Reuse and of cross-layer reuse such as
IndexCache. With $c>k$ the work splits, as in PIVOT-Refine, and once
the proposed $A$ contains $U$, rescoring it reproduces every $\mathcal T_j$. The union
is therefore the shared scan's only target, and the question becomes whether one shared
representation can place $U$ inside a budget-sized $A$.

\textbf{O3: The mean-pooled surrogate falls short, and the shortfall is representational rather than budgetary.}
PIVOT's answer is a mean-pooled surrogate query (the \emph{proxy} of PIVOT), which
averages the members' queries. Its total loss splits in two,
\begin{equation}
\underbrace{1-R(A)}_{\text{total loss}}=\underbrace{\big(1-R^\star(c)\big)}_{\text{capacity loss}}+\underbrace{\big(R^\star(c)-R(A)\big)}_{\text{surrogate gap}},
\label{eq:decomp}
\end{equation}
where the second term, the \textbf{surrogate gap}, is what the representation forfeits
within the budget. That gap widens with context at every width and is most severe in
the worst layer, which sets deployed quality because prefill runs the layers in series
(Figure~\ref{fig:motivation}b). In the longest contexts the capacity ceiling stays
high, yet the mean-pooled surrogate falls far below it, and max pooling at the same
budget does worse still (\S\ref{sec:exp-abl}). The shortfall is therefore
representational: a larger candidate set cannot recover keys that the shared query
never ranked. Capacity becomes a second constraint only once the union outgrows the
budget, and even then it catches the gap only under the stricter top-$k$ coverage
(Figure~\ref{fig:motivation-topk}).

\textbf{O4: The gap is a max-versus-mean mismatch, which no fixed pooling closes.}
To cover the union, a shared score must rank a key by whether any member selects it,
that is, by the pointwise maximum of the members' indexer scores,
\begin{equation}
s_U(n)=\max_{j\in G} I_{j,n}=\max_{j\in G}\sum_{h} w^{I}_{j,h}\operatorname{ReLU}\!\big(\mathbf q^{I}_{j,h}\cdot \mathbf k^{I\text{Comp}}_{n}\big).
\label{eq:max}
\end{equation}
A mean-pooled surrogate query instead scores keys with the members' average, in which a
direction that only one member wants keeps $1/g$ of its weight, so the keys along it
fall below the cut. DefensiveKV~\citep{defensivekv} reaches the same diagnosis in
KV-cache eviction. A longer prefix gives each member more keys of its own, which raises
$\rho$ (Figure~\ref{fig:motivation}a) and is why the gap widens with context. No fixed
pooling rule escapes this, since pooling hidden states or averaging queries only mixes
the members' own queries at preset weights (Appendix~\ref{app:abl-pooling}). The query
that best serves the union need not be such a mix, which points toward learning the
surrogate query itself.

\textbf{O5: Tolerance for sharing differs across layers but is stable within each.}
Learning addresses how well one query serves a group, not how wide the group should be,
and that width differs across layers (Figure~\ref{fig:motivation}c). The ranking barely
moves with $g$, with L0 the hardest layer at every width and L17 nearly free even at
$g=64$. A single global width is therefore pinned by the least tolerant layer, whereas a
stable ranking lets the width be chosen per layer once before inference rather than per
input. A learned shared representation (O3, O4) and a width and budget specialized per
layer (O5) are thus the two pillars of GroupIndex.

\section{Method}
\label{sec:method}

\begin{figure}[t]
\centering
\includegraphics[width=\textwidth]{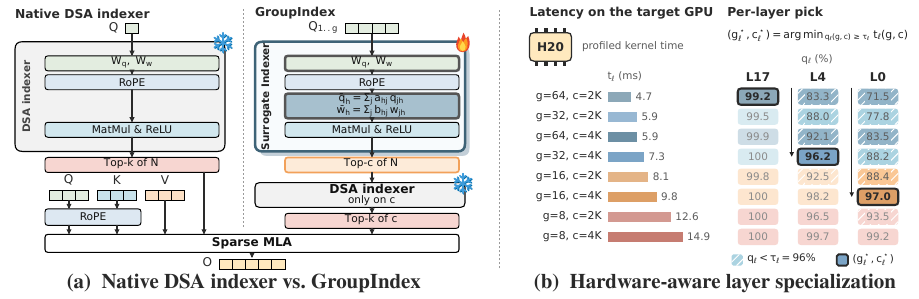}
\caption{\textbf{GroupIndex learns a shared query per group and picks each layer's $(g,c)$
by latency.}
\textbf{(a)} A Surrogate Indexer proposes a shared top-$c$ that the frozen native indexer
re-ranks.
\textbf{(b)} Each layer takes the fastest setting (H20, 512K) whose top-$p$ coverage clears
$96\%$.}
\label{fig:framework}
\vspace{-0.5cm}
\end{figure}

\subsection{The Surrogate Indexer}
\label{sec:method-surrogate}


\textbf{Scoring projections.}
At each position $j$ of a group $G$, $W_q$ and $W_w$ map the hidden state $h_j$ to a
query $q_{j,h}=(W_q\,h_j)_h$ and a gate $w_{j,h}=(W_w\,h_j)_h$ for each indexer head $h$,
in the native form of \S\ref{sec:prelim-background} with its low-rank factorization and
rotary.

\textbf{Head-wise query aggregation.}
The per-position queries and gates are then contracted into one query and one gate per
head, with learned weights $a,b\in\mathbb R^{H^{I}\times g}$,
\begin{equation}
\bar q_h=\sum_{j\in G} a_{hj}\,q_{j,h},
\qquad
\bar w_h=\sum_{j\in G} b_{hj}\,w_{j,h}.
\label{eq:agg}
\end{equation}
Each head weighs the positions on its own, so different heads can follow different
members of the group. The aggregation has to act on queries, before the scan. The score
is linear in the query up to the ReLU, so one aggregated query costs one pass over the
keys, whereas combining per-position scores would cost $g$ passes, the very cost that
grouping removes.

\textbf{Surrogate score.}
The surrogate query scores all $N$ keys in one pass,
$\hat s_n=\sum_{h}\bar w_h\operatorname{ReLU}(\bar q_h\cdot\mathbf k^{I\text{Comp}}_{n})$,
and its top-$c$ keys form the shared candidate set $A$. With native weights and
$a=b=1/g$ it is PIVOT's mean-pooled surrogate query, the special case with fixed
$\bar q_h$ and $\bar w_h$.

The two parts are trained together because each falls short alone. Reweighting native
queries cannot add a direction they lack, and new projections under a fixed average
leave a direction that only one position wants with $1/g$ of its weight (O4), since
averaging commutes with the linear projections. Trained together, the projections can
supply the missing directions and the aggregation can give them weight, and in deep
layers neither part alone recovers most of the gain (Table~\ref{tab:abl-agg-backbone}).
The claim is bounded. Because the ReLU acts after the aggregation, no single scan
reproduces the per-position maximum, so the Surrogate Indexer learns an approximation to
the ranking that the union needs.

\subsection{Training}
\label{sec:method-train}


\begin{figure}[t]
\centering
\includegraphics[width=\textwidth]{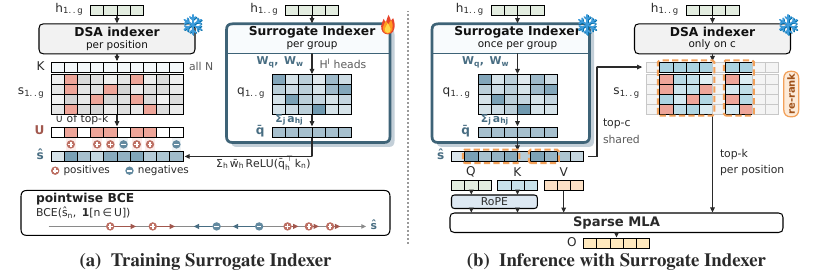}
\caption{\textbf{The Surrogate Indexer learns union membership and only proposes
candidates.}
\textbf{(a)} The union of the frozen native indexer's top-$k$ sets labels keys for a
pointwise BCE.
\textbf{(b)} One scan per group keeps a shared top-$c$ that the native indexer re-ranks
per position.}
\label{fig:train-infer}
\end{figure}

\textbf{Pointwise BCE loss.}
The labels come from the native indexer itself. Run frozen over the prefix, it gives
each position $j\in G$ its top-$k$ set $\mathcal T_j$, and each key is labeled by
whether it belongs to their union $U$ (Figure~\ref{fig:train-infer}a). The positives $\mathcal P=U$ are the keys some
position selects natively, and the negatives $\mathcal N$ are sampled from the keys
outside the union. The surrogate score $\hat s_n$ is trained against these labels with a
pointwise binary cross-entropy,
\begin{equation}
\mathcal L=\operatorname*{mean}_{n\in\mathcal P\cup\mathcal N}\mathrm{BCE}\big(\hat s_n,\ \mathbf 1[n\in U]\big).
\label{eq:loss}
\end{equation}
A key is either selected by some position or not, and the BCE places positives high and
negatives low on one absolute scale, so the scores do not drift as a set.

\subsection{Inference}
\label{sec:method-infer}


\textbf{Surrogate scan.}
The Surrogate Indexer scans the prefix once per group and keeps the top-$c$ keys of
$\hat s$ as the shared candidate set $A$ (Figure~\ref{fig:train-infer}b).

\textbf{In-candidate re-ranking.}
Each position then re-ranks its candidate set $\mathcal C_j$, built from $A$ (Appendix~\ref{app:deploy}), with its own native query and gate, applying
Eq.~\eqref{eq:indexer} over $\mathcal C_j$ instead of the whole prefix, and passes its
top-$k$ to the Sparse MLA, recovering $\mathcal T_j$ whenever $\mathcal C_j$ contains it
(O2).

\textbf{Cost and deployment.}
The full-prefix scan that the native indexer would repeat for every position is paid once
per group, so scoring a group over the prefix's $N$ compressed keys costs $O(N+gc)$
instead of the native $O(gN)$. Only this
proposal step changes, so the Sparse MLA still attends through the native selection, no
key leaves the cache, and the rest of the model sees the interface of native DSA. No
position is scored against a key it cannot see, but because a group shares one surrogate
query, a position's candidates can depend on later tokens of its own group: prefix
consistency holds per block rather than per position
(Appendices~\ref{app:deploy} and~\ref{app:deploy-engine}). The
module therefore deploys as a sidecar with the model weights unchanged, and its
per-layer Surrogate Indexers together hold about 270M parameters, 0.095\% of the
backbone's 284B, nearly all in the scoring projections.

\subsection{Hardware-aware layer specialization}
\label{sec:method-spec}

The group width $g$ and the candidate budget $c$, left open so far, need not be global
choices. The width a layer tolerates is stable and differs widely across layers (O5),
so giving each layer its own $(g,c)$ turns the tolerance that one global setting leaves
unused into speed (Figure~\ref{fig:framework}b).

\textbf{Exact per-layer plan.}
The per-layer choice can be solved exactly because the layers do not compete. A layer's
coverage depends only on its own $(g,c)$, and prefill runs the layers in sequence, so
their latencies add. The fastest plan that keeps every layer above its floor
$\tau_\ell$ therefore splits into one choice per layer, the fastest setting that clears
that layer's floor,
\begin{equation}
\min_{\{(g_\ell,c_\ell)\}}\ \sum_{\ell} t_\ell(g_\ell,c_\ell)\ \ \text{s.t.}\ \ R_\ell(g_\ell,c_\ell)\ge\tau_\ell\ \ \forall\ell
\quad\Longrightarrow\quad
(g_\ell^\star,c_\ell^\star)=\!\operatorname*{arg\,min}_{\,R_\ell(g,c)\ge\tau_\ell}\, t_\ell(g,c),
\label{eq:layer-plan}
\end{equation}
where $t_\ell$ and $R_\ell$ are the latency and the offline top-$p$ coverage of a
setting at layer $\ell$.

\textbf{Profiled latency.}
The latency $t_\ell$ is profiled on the target GPU rather than counted in FLOPs, since a
fixed per-layer cost that does not shrink with $g$ makes FLOPs overstate what a wider
group saves. In Figure~\ref{fig:framework}b, an eightfold wider group at the same budget
cuts H20 latency by less than a factor of three. Minimizing latency spends the slack of
easy layers, lowering layer-averaged coverage by about a point, the right trade when the
worst layer sets output quality.

\definecolor{oursbg}{rgb}{0.91,0.94,0.98}
\providecommand{\TODO}[1]{\textcolor{red}{[TODO: #1]}}

\section{Experiments}
\label{sec:exp}

\begin{table}[t]
\centering
\caption{\textbf{GroupIndex keeps near-dense accuracy at four times the group width of
PIVOT-Refine.} \textbf{Bold} and \underline{underline} mark the best and second-best
non-baseline method.}
\label{tab:main}
\begingroup
\setlength{\tabcolsep}{4pt}
\setlength{\aboverulesep}{0pt}
\setlength{\belowrulesep}{0pt}
\renewcommand{\arraystretch}{1.35}
\resizebox{\textwidth}{!}{%
\begin{tabular}{l ccc cc cccccc c}
\toprule
\multirow{3}{*}{\textbf{Method}}
  & \multicolumn{3}{c}{\textbf{LongBench-v2}}
  & \multicolumn{2}{c}{\textbf{LongMemEval}}
  & \multicolumn{6}{c}{\textbf{RULER}}
  & \textbf{Speedup} \\
\cmidrule(lr){2-4}\cmidrule(lr){5-6}\cmidrule(lr){7-12}
  & Short & Medium & Long
  & S & M
  & 64K & 128K & 256K & 512K & 1M & AVG
  & {\scriptsize @\,1M} \\[-2pt]
  & {\scriptsize(33K)} & {\scriptsize(127K)} & {\scriptsize(391K)}
  & {\scriptsize(112K)} & {\scriptsize(509K)}
  & & & & & & & \\
\midrule
DSA (baseline)
  & 55.0 & 49.3 & 54.6
  & 85.6 & 40.4
  & 96.6 & 96.0 & 89.8 & 88.3 & 87.72 & 91.68
  & 1.00$\times$ \\
\midrule
Random ($g{=}4$)
  & 48.3 & 36.7 & 38.0
  & 54.2 & 23.6
  & 71.9 & 61.2 & 48.8 & 43.9 & 39.44 & 53.05
  & 3.72$\times$ \\
Recency ($g{=}4$)
  & 47.8 & 35.8 & 45.4
  & 35.8 & 21.4
  & 58.9 & 51.5 & 43.0 & 41.5 & 33.26 & 45.63
  & 3.72$\times$ \\
\cmidrule{1-13}
IndexCache (Reuse, $g{=}4$)
  & 53.3 & 45.1 & 53.7
  & \underline{87.0} & 41.0
  & 95.4 & 94.5 & 88.2 & 86.6 & 83.69 & 89.68
  & 3.50$\times$ \\
IndexCache (Refine, $g{=}4$)
  & 55.6 & 47.4 & 51.9
  & 86.6 & 40.8
  & 96.0 & 95.5 & 89.0 & \underline{87.9} & 86.29 & 90.94
  & 3.26$\times$ \\
Quest-style bound ($g{=}8$)
  & 56.1 & \textbf{51.2} & 53.7
  & 84.8 & 38.0
  & \textbf{96.4} & 94.6 & 85.3 & 83.4 & 75.0 & 86.97
  & 3.89$\times$ \\
PIVOT-Refine ($g{=}4$)
  & 55.6 & 50.2 & \underline{55.6}
  & 85.2 & \underline{41.4}
  & \textbf{96.4} & \underline{95.6} & \underline{89.7} & 87.8 & 86.82 & 91.26
  & 3.72$\times$ \\
PIVOT-Refine ($g{=}8$)
  & \textbf{57.2} & \underline{50.7} & 54.6
  & 85.4 & \underline{41.4}
  & 95.8 & 94.1 & 86.5 & 83.0 & 79.98 & 87.88
  & 7.18$\times$ \\
\midrule
\rowcolor{oursbg}
\textbf{GroupIndex} ($g{=}16$)
  & \underline{56.7} & 49.8 & \textbf{56.5}
  & \textbf{87.8} & \textbf{41.8}
  & 96.0 & \textbf{95.7} & 89.6 & \textbf{88.2} & \underline{87.32} & \underline{91.36}
  & \underline{11.23$\times$} \\
\rowcolor{oursbg}
\quad$\hookrightarrow$\,+\,layer spec.
  & 54.4 & \underline{50.7} & \underline{55.6}
  & 85.8 & \underline{41.4}
  & \underline{96.1} & 95.4 & \textbf{89.9} & \textbf{88.2} & \textbf{87.38} & \textbf{91.40}
  & \textbf{15.67$\times$} \\
\bottomrule
\end{tabular}}
\endgroup
\end{table}

\subsection{Setup}
\label{sec:exp-setup}

All experiments use DeepSeek-V4-Flash~\citep{deepseek_v4}, with fixed configurations at
$c=2048$ or $c=4096$  and a layer-specialized plan picking $(g_\ell,c_\ell)$ per layer under a
worst-layer top-$p$ floor of $\tau=96\%$ on the validation windows, which also select
the checkpoints; independent test documents are kept for evaluation
(Appendix~\ref{app:abl-protocol}). The Surrogate Indexers of all 21 layers train
with the pointwise BCE of \S\ref{sec:method-train} in about 37 H20 GPU-hours in total at
$g=16$ (Appendix~\ref{app:cost}). Baseline-anchored initialization makes step~0 coincide
with PIVOT's mean-pooled aggregation (Appendix~\ref{app:method-train}). Speedup is that of the indexer's scoring stage
over the dense indexer. End-to-end prefill runs on eight H20 GPUs with tensor
parallelism.

PIVOT-Refine, which we reimplement on V4, runs the same two-stage pipeline as GroupIndex
with the training-free mean-pooled surrogate query, and PIVOT-Reuse applies the group's
shared top-512 directly. IndexCache, also reimplemented, computes the selection in one
Full layer of every four, and the other three Shared layers reuse it (Reuse). We add a
Refine variant of our own, in which each Shared layer re-selects its own top-512 from
2048 candidates proposed by its Full layer (Refine). Random and Recency replace only the
candidate source and read no content. RULER~\citep{ruler} covers 13 tasks from 64K to
1M tokens, and LongBench-v2~\citep{longbenchv2} and LongMemEval~\citep{longmemeval}
fit prompts into 512K tokens.

\subsection{Main results}
\label{sec:exp-main}

Learning the surrogate pushes out the frontier between accuracy and speed that bounds
query sharing (Figure~\ref{fig:teaser}b, Table~\ref{tab:main}). The mean-pooled
surrogate of PIVOT-Refine dilutes what each member needs alone (O4), so its RULER score
at 512K falls steeply once the group exceeds four queries. GroupIndex learns the shared
query instead, matches the dense indexer up to $g=16$ and leads PIVOT-Refine by 12.1
points at about the same speed. Matching its accuracy forces
PIVOT-Refine back to $g=4$, at less than half the speed of GroupIndex. Cross-layer
sharing meets the same limit on an axis where the union grows faster (O1), so IndexCache
stays below 4$\times$ while its Reuse variant already falls to 86.6 at 512K.
GroupIndex keeps this accuracy out to 1M, staying within 0.4 points of DSA on RULER,
while IndexCache (Reuse) falls 4.0 behind and PIVOT-Refine at $g=8$ 7.7.
Speed thus follows the widest group a method can share while matching the dense
indexer.

Accuracy depends mainly on the coverage of the candidate set, because in-candidate
re-ranking can only keep keys that the candidate set contains (O2). Random and Recency
show this most clearly, losing more than 35 RULER points under the same re-ranking and
budget. The surrogate-based methods, by contrast, match the dense indexer on LongBench-v2
and LongMemEval, so at these lengths one shared scan per query group costs little
accuracy. Cross-layer sharing loses more, as IndexCache drops
further below the dense indexer on the longer splits of LongBench-v2 (O1). Learned and
mean-pooled surrogates are nearly indistinguishable on these two suites, while the
advantage of learning shows on RULER, where multi-key retrieval depends on the keys that
averaging dilutes.

\subsection{Efficiency results}
\label{sec:exp-speed}

\begin{figure}[t]
\centering
\includegraphics[width=\textwidth]{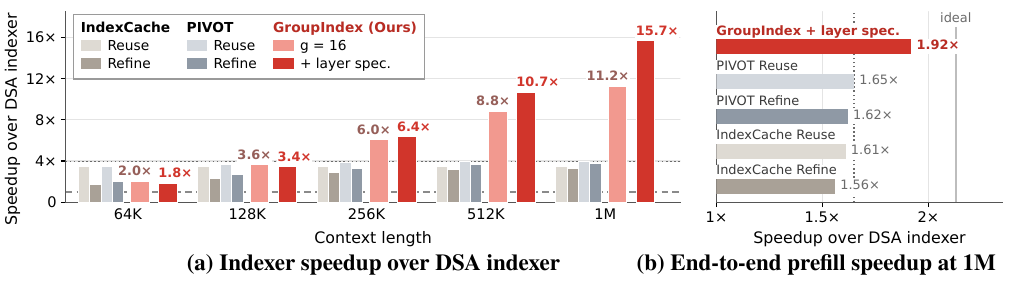}
\caption{\textbf{Scoring-stage savings grow with context and speed up long-context
prefill.} Dotted lines mark the best prior method, and the ideal has no scoring stage.}
\label{fig:speedup}
\vspace{-0.5cm}
\end{figure}

\textbf{Kernel speedup.}
The kernel speedup grows with context. The surrogate scan reads the whole history but
runs once per group, so its cost shrinks by a factor of $g$, while recomputing the
surrogate's queries and re-ranking inside the candidates cost the same at every length
(\S\ref{sec:method-infer}). At 64K this fixed work still dominates, so GroupIndex only
ties PIVOT-Refine at $g=4$ and trails both Reuse variants. As the history grows the scan
takes over, and at 1M the scoring stage at $g=16$ runs 11.2$\times$ faster than the
dense indexer, and 15.7$\times$ with layer specialization (Figure~\ref{fig:speedup}a).

\textbf{End-to-end prefilling speedup.}
Outside the kernel, the saving is capped by the share of prefill that the scoring stage
takes, and that share grows with context, so the end-to-end gain comes mainly from long
contexts (Figure~\ref{fig:speedup}b). At 1M the stage takes a little over half of prefill
time, and GroupIndex with layer specialization reaches 1.92$\times$, close to the ideal
of removing the stage entirely. Prior methods stay further from this ideal, because they
share across only four queries or four layers, which keeps their kernel speedup below
4$\times$ and leaves more than a quarter of the scoring time in place.

\subsection{Ablations}
\label{sec:exp-abl}

\textbf{Representation versus budget.}
The width limit lies mainly in the representation rather than the budget
(Table~\ref{tab:abl-g-c}). At a fixed budget, PIVOT-Refine loses accuracy with every
doubling of the group, as more members stand behind one averaged query (O4). GroupIndex
stays near the dense indexer up to $g=32$, and its lead grows to 14.5 RULER points at
$g=64$. Their coverage margin does not grow in step, so the lead comes less from how
much of the union averaging loses than from which keys, those that only a few members
need. Doubling the budget costs speed at every width, yet it moves the RULER average of
GroupIndex by less than a point, mostly at $g=64$, because there the union of the
members' selections no longer fits in the budget (O3). Speed should therefore come from
wider groups, whose accuracy learning keeps close to the dense indexer, and a larger
budget is worth its cost only where the union no longer fits. On independent test
documents every configuration of Table~\ref{tab:abl-g-c} stays within 0.5 points of its
validation coverage, and 0.8 under top-$k$ (Appendix~\ref{app:coverage-test}).

\begin{table}[t]
\centering
\caption{\textbf{The learned surrogate widens its lead as the group grows, and doubling
$c$ pays off mainly at the widest group.} Bold marks where GroupIndex beats PIVOT-Refine
at the same budget and where doubling $c$ helps. Coverage is compared only within a
budget.}
\label{tab:abl-g-c}
\begingroup
\setlength{\tabcolsep}{2pt}
\setlength{\aboverulesep}{0pt}
\setlength{\belowrulesep}{0pt}
\renewcommand{\arraystretch}{1.5}
\resizebox{\textwidth}{!}{%
\begin{tabular}{c ccc ccc ccc}
\toprule
\multirow{3}{*}{$g$}
  & \multicolumn{3}{c}{\textbf{RULER}: AVG (512K)}
  & \multicolumn{3}{c}{\textbf{Coverage}: top-$p$ (top-$k$)}
  & \multicolumn{3}{c}{\textbf{Speedup} @\,512K} \\
\cmidrule(lr){2-4}\cmidrule(lr){5-7}\cmidrule(lr){8-10}
  & PIVOT-Refine & \multicolumn{2}{c}{GroupIndex}
  & PIVOT-Refine & \multicolumn{2}{c}{GroupIndex}
  & PIVOT-Refine & \multicolumn{2}{c}{GroupIndex} \\
\cmidrule(lr){3-4}\cmidrule(lr){6-7}\cmidrule(lr){9-10}
  & $c{=}2048$ & $c{=}2048$ & $c{=}4096$
  & $c{=}2048$ & $c{=}2048$ & $c{=}4096$
  & $c{=}2048$ & $c{=}2048$ & $c{=}4096$ \\
\midrule
8  & 89.85 (83.0) & \textbf{92.48 (88.2)} & 92.58 (88.3)
   & 95.19 (91.60) & \textbf{98.53 (96.78)} & 99.83 (99.64)
   & 6.75$\times$  & 5.65$\times$  & 4.78$\times$ \\
16 & 84.93 (75.6) & \textbf{92.38 (88.2)} & 92.43 (88.1)
   & 93.04 (88.16) & \textbf{96.74 (93.18)} & 99.40 (98.73)
   & 11.71$\times$ & 8.80$\times$  & 7.31$\times$ \\
32 & 80.00 (70.6) & \textbf{92.55 (87.7)} & 92.45 (88.4)
   & 91.63 (85.94) & \textbf{95.00 (89.98)} & 98.69 (97.34)
   & 18.39$\times$ & 12.14$\times$ & 9.82$\times$ \\
64 & 76.65 (67.1) & \textbf{91.13 (84.7)} & \textbf{91.98 (86.5)}
   & 90.08 (83.57) & \textbf{92.78 (86.73)} & 97.29 (95.04)
   & 25.41$\times$  & 15.14$\times$ & 12.02$\times$ \\
\bottomrule
\end{tabular}}
\endgroup
\end{table}

\textbf{Joint training of the two parts.}
Training the head-wise query aggregation and the scoring projections together raises
top-$p$ coverage more than training either part alone in every layer shown, as
\S\ref{sec:method-surrogate} anticipates (Table~\ref{tab:abl-agg-backbone}). In deep
layers the joint gain is about three to five times that of the better part alone. Much
of it comes from the interaction, the gain that neither part delivers alone, which
supplies over three-fifths of the 4.24-point joint gain at L10 and grows with context
(Table~\ref{tab:abl-joint-len}). Joint training therefore carries most of the gain in
deep layers at long context and is central to the design.

\begin{table}[h]
\centering
\begin{minipage}[t]{0.49\textwidth}
\centering
\caption{\textbf{Aggregation and projections are complementary.} Top-$p$ gain over
step~0 at $g{=}16$, $c{=}4$K. Inter.\ $=$ Both $-$ Agg.\ only $-$ Proj.\ only.}
\label{tab:abl-agg-backbone}
\begingroup
\setlength{\tabcolsep}{2pt}
\setlength{\aboverulesep}{0pt}
\setlength{\belowrulesep}{0pt}
\renewcommand{\arraystretch}{1.35}
\scriptsize
\begin{tabular}{l c ccc cc}
\toprule
\multirow{2}{*}{\textbf{Layer}} & \multirow{2}{*}{\textbf{Step 0}} & \textbf{Agg.}
  & \textbf{Proj.} & \multirow{2}{*}{\textbf{Both}}
  & \multicolumn{2}{c}{\textbf{Inter.}} \\
\cmidrule(lr){6-7}
  & & \textbf{only} & \textbf{only} & & \textbf{All} & \textbf{\boldmath$>$256K} \\
\midrule
L0  & 89.54 & $+$5.43 & $+$4.79 & \textbf{\boldmath$+$8.72} & $-$1.50 & $-$2.55 \\
L4  & 95.15 & $+$1.76 & $+$2.16 & \textbf{\boldmath$+$4.00} & $+$0.08 & $+$0.10 \\
\midrule
L10 & 94.47 & $+$0.53 & $+$1.11 & \textbf{\boldmath$+$4.24} & \textbf{\boldmath$+$2.61}
  & \textbf{\boldmath$+$4.31} \\
L11 & 96.10 & $+$0.19 & $+$0.61 & \textbf{\boldmath$+$2.91} & \textbf{\boldmath$+$2.11}
  & \textbf{\boldmath$+$3.70} \\
L19 & 95.49 & $+$1.07 & $+$1.22 & \textbf{\boldmath$+$3.64} & \textbf{\boldmath$+$1.35}
  & \textbf{\boldmath$+$2.46} \\
\bottomrule
\end{tabular}
\endgroup
\end{minipage}\hfill
\begin{minipage}[t]{0.48\textwidth}
\centering
\caption{\textbf{Per-layer plans run up to 43\% faster at a matched floor.} Each row
matches a uniform plan's worst-layer coverage.}
\label{tab:layer-spec}
\begingroup
\setlength{\tabcolsep}{3pt}
\setlength{\aboverulesep}{0pt}
\setlength{\belowrulesep}{0pt}
\renewcommand{\arraystretch}{1.6}
\scriptsize
\begin{tabular}{l c c c c}
\toprule
\textbf{Uniform plan} & \textbf{Floor} & \textbf{Uniform}
  & \textbf{Per-layer} & \textbf{Gain} \\
\midrule
$g{=}8$,  $c{=}4$K & 97.81 & 4.78$\times$  & 6.81$\times$  & $+$42.5\% \\
\textbf{\boldmath $g{=}16$, $c{=}4$K} & \textbf{96.07} & \textbf{7.31$\times$}
  & \textbf{10.47$\times$} & \textbf{\boldmath$+$43.3\%} \\
$g{=}32$, $c{=}4$K & 88.20 & 9.82$\times$  & 13.23$\times$ & $+$34.8\% \\
$g{=}64$, $c{=}4$K & 83.51 & 12.02$\times$ & 14.45$\times$ & $+$20.3\% \\
\midrule
$g{=}64$, $c{=}2$K & 71.46 & 15.14$\times$ & 15.14$\times$ & 0.0\% \\
\bottomrule
\end{tabular}
\endgroup
\end{minipage}
\end{table}

\textbf{Hardware-aware layer specialization.}
Choosing the group width and budget per layer turns the spread between layers into
speed, since a uniform plan holds every layer to the width its least tolerant layer
allows (O5). Letting the easy layers take wider groups runs the scoring stage over
40\% faster at the floor that uniform $g=16$ reaches with $c=4096$
(Table~\ref{tab:layer-spec}). Task accuracy shows the same gain, as the plan of the main
results matches the RULER accuracy of GroupIndex at $g=16$ and $c=2048$ while its
scoring stage runs 21\% faster (Figure~\ref{fig:teaser}b).

Appendix~\ref{app:loss} describes the loss design, and Appendix~\ref{app:abl} the
remaining ablations, where max pooling falls below the mean at every width.

\section{Conclusion}

Within the widths we study, sharing one indexer scan across a query group is limited mainly by the surrogate gap rather than the candidate budget, since averaging the members' queries dilutes keys that individual members need. GroupIndex jointly learns head-wise query aggregation and scoring projections in a Surrogate Indexer that only proposes candidates to the native indexer, and applies hardware-aware layer specialization to select each layer's query-group width and candidate budget. On DeepSeek-V4-Flash, it matches the dense indexer's accuracy on LongBench-v2, LongMemEval and RULER up to 1M tokens, and at 1M tokens it speeds up the indexer about 15.7$\times$ and end-to-end prefill up to 1.92$\times$.

\bibliography{iclr2027_conference}
\bibliographystyle{iclr2027_conference}

\newpage
\appendix

\definecolor{surrblue}{rgb}{0.05,0.35,0.70}
\definecolor{nativeteal}{rgb}{0.00,0.50,0.40}
\definecolor{exemptgray}{rgb}{0.45,0.45,0.45}

\providecommand{\covpair}[2]{#1$\to$#2}

\section{Measurements behind the preliminary study}
\label{app:prelim}

The capacity ceiling of Figure~\ref{fig:motivation} is conservative. Its union oracle
keeps the whole union when the budget holds it, and otherwise the $c$ union keys with
the highest native scores. Top-$p$ coverage weights these keys unequally, so when the
union overflows the budget a differently chosen set could score slightly higher, and
the ceiling can only overstate the capacity loss and understate the surrogate gap. All
coverage in the figure is top-$p$ coverage at $c=4096$ on the 600 held-out windows of
Appendix~\ref{app:abl-protocol}, and Figure~\ref{fig:motivation-topk} repeats it under
top-$k$ coverage.

Panel (a) shows the union inflation ratio in a shallow, a middle and a deep CSA layer,
for query groups of $g=8$ to $64$ beside layer groups of the same size, which stop at
$g=16$ because the model has 21 CSA layers. Its dashed lines mark the largest unions
that $c=2048$ and $c=4096$ hold. The two axes are orthogonal, so sharing across queries
can still be combined with reuse across layers. Panel (c) covers the same widths over
all length buckets, with per-layer values in Appendix~\ref{app:coverage}.

\begin{figure}[htbp]
\centering
\includegraphics[width=\textwidth]{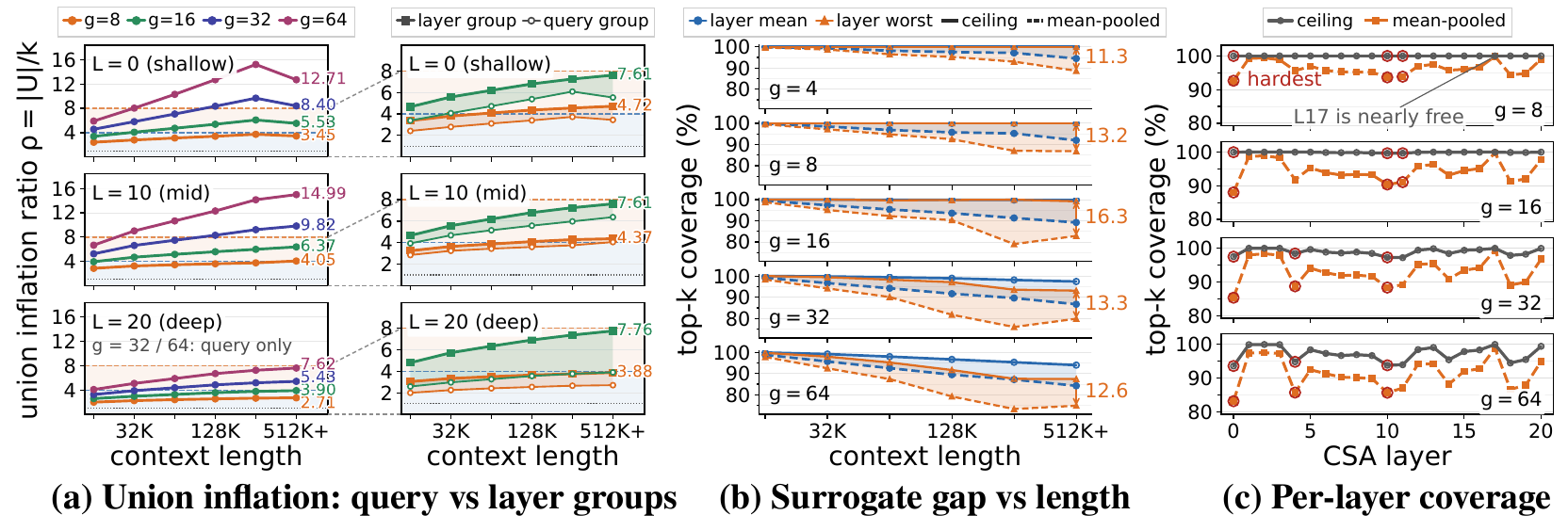}
\caption{\textbf{Figure~\ref{fig:motivation} repeated with top-$k$ coverage.} Panels (b)
and (c) use top-$k$ coverage in place of top-$p$ coverage, and panel (a) is unchanged
because the union inflation ratio does not depend on the coverage measure.}
\label{fig:motivation-topk}
\end{figure}

\section{Training and deploying the Surrogate Indexer}
\label{app:method}

\subsection{Training starts from the training-free baseline}
\label{app:method-train}

Training starts from the training-free baseline. The scoring projections copy the native
weights and $a=b=1/g$, so at step~0 the Surrogate Indexer is exactly the mean-pooled
surrogate query of PIVOT, and every gain is a same-model improvement over it.
Algorithm~\ref{alg:train} trains one CSA layer with the initialization above, the pointwise BCE of
Eq.~\eqref{eq:loss} and the key roles of Appendix~\ref{app:loss-principle}, under the
hyperparameters of Table~\ref{tab:hparams}.

\begin{algorithm}[htbp]
\caption{Training the Surrogate Indexer of one CSA layer.}
\label{alg:train}
\begin{algorithmic}[1]
\Require windows cached once from the frozen backbone, each a group $G$ of $g$
  consecutive positions with hidden states $h_j$, the compressed keys of its prefix
  and the native top-$2k$ keys of every position
\Statex \hspace{\algorithmicindent}budgets $c\in\{2048,4096\}$ and token budget $k$
\Ensure $W_q$, $W_w$, $a$ and $b$ of the layer, with one checkpoint per budget $c$
\State copy the native indexer weights into $W_q,W_w$ and set $a=b=1/g$
  \Comment{baseline-anchored initialization}
\For{270K steps, five epochs over batches of 8 windows}
  \ForAll{windows $G$ in the batch}
    \State \textcolor{nativeteal}{$\mathcal P\gets U=\bigcup_{j\in G}\mathcal T_j$}
      \Comment{\textcolor{nativeteal}{incumbents}}
    \State \textcolor{exemptgray}{$\mathcal B\gets$ keys ranked $k{+}1$ to $2k$ by some
      $j\in G$, outside $U$} \Comment{\textcolor{exemptgray}{borderline, exempted}}
    \State $R\gets 4{,}096$ random keys outside $U\cup\mathcal B$ \Comment{mining pool}
    \State compute $\hat s_n$ for $n\in\mathcal P\cup R$ with the current parameters
      \Comment{\S\ref{sec:method-surrogate}}
    \State \textcolor{surrblue}{$\mathcal N\gets$ top 512 of $R$ by $\hat s$}
      \Comment{\textcolor{surrblue}{contenders, mined online}}
    \State $\ell_G\gets\operatorname{mean}_{n\in\mathcal P\cup\mathcal N}
      \mathrm{BCE}\big(\hat s_n,\mathbf 1[n\in U]\big)$ \Comment{pointwise BCE, Eq.~\eqref{eq:loss}}
  \EndFor
  \State take an AdamW~\citep{adamw} step without weight decay on $\ell_G$ averaged over the batch,
    after clipping the layer's gradient norm to 1, with learning rates $10^{-4}$ for
    $W_q,W_w$ and $10^{-2}$ for $a,b$
  \If{the step is a multiple of 2{,}000}
    \State for each $c$, save a checkpoint when its top-$c$ holds a larger share of the
      union on 600 validation windows than at any earlier check
  \EndIf
\EndFor
\end{algorithmic}
\end{algorithm}

\subsection{Deployment stays causal behind the native interface}
\label{app:deploy}

The $g$ positions of a group are causal and see prefixes of different lengths, so the
shared candidate set keeps only keys in the prefix that every member sees. The newest keys,
visible only to the later members, form a near window $\mathcal W_j$ of about $g/4$ keys
that each position receives without competition, cut at its own causal limit,
\begin{equation}
\mathcal C_j \;=\; \underbrace{A=\operatorname{top\text{-}}c\,(\hat s)}_{\text{shared, competitive}} \;\cup\; \underbrace{\mathcal W_j}_{\text{near window}} .
\label{eq:candidates}
\end{equation}
The window keeps the scan causal, since the surrogate never ranks a key that some member
cannot see. It also costs little, since a single surrogate query has little basis to
rank the newest keys and they are few.

Algorithm~\ref{alg:infer} puts these steps together for one CSA layer during prefill and
hands the selected sets to the Sparse MLA through the native DSA interface. A layer
whose prefix holds at most $2c$ keys runs the native indexer directly, since its top-$c$
would already cover at least half of the prefix and leave little to save. The
aggregation adds only $2H^{I}g$ parameters per layer, so nearly all of the Surrogate
Indexer's parameters sit in the scoring projections.

\begin{algorithm}[htbp]
\caption{GroupIndex inference in one CSA layer during prefill.}
\label{alg:infer}
\begin{algorithmic}[1]
\Require hidden states $h_j$, native indexer queries $\mathbf q^{I}_{j,h}$ and weights
  $w^{I}_{j,h}$ of the positions $j$ in a prefill chunk
\Statex \hspace{\algorithmicindent}the $N$ compressed keys $\mathbf k^{I\text{Comp}}_{n}$ of
  the prefix
\Statex \hspace{\algorithmicindent}group width $g$ and candidate budget $c$ of the layer, fixed
  or from Eq.~\eqref{eq:layer-plan}, and token budget $k$
\Ensure the selected set $\widehat{\mathcal T}_j$ of $k$ keys for every position $j$,
  which equals $\mathcal T_j$ whenever $\mathcal C_j$ contains it
\If{$N\le 2c$} \Comment{short prefix}
  \State \Return the native top-$k$ set of every position, Eq.~\eqref{eq:indexer}
\EndIf
\ForAll{groups $G$ of $g$ consecutive positions, aligned to multiples of $g$}
  \Statex \textcolor{surrblue}{\textbf{Surrogate scan, once per group}}
  \State \textcolor{surrblue}{$q_{j,h}\gets(W_q h_j)_h$,\ \ $w_{j,h}\gets(W_w h_j)_h$ for
    $j\in G$} \Comment{\textcolor{surrblue}{scoring projections}}
  \State \textcolor{surrblue}{$\bar q_h\gets\sum_{j\in G}a_{hj}\,q_{j,h}$,\ \
    $\bar w_h\gets\sum_{j\in G}b_{hj}\,w_{j,h}$} \Comment{\textcolor{surrblue}{Eq.~\eqref{eq:agg}}}
  \State \textcolor{surrblue}{$\hat s_n\gets\sum_{h}\bar w_h\operatorname{ReLU}(\bar q_h\cdot
    \mathbf k^{I\text{Comp}}_{n})$ for $n=1,\dots,N$}
    \Comment{\textcolor{surrblue}{one pass over the prefix}}
  \State \textcolor{surrblue}{$A\gets\operatorname{Top\text{-}}c(\hat s)$, keeping only keys
    before the near window of $G$}
  \Statex \textcolor{nativeteal}{\textbf{In-candidate re-ranking, per position}}
  \ForAll{$j\in G$}
    \State \textcolor{nativeteal}{$\mathcal C_j\gets A\cup\mathcal W_j$}
      \Comment{\textcolor{nativeteal}{Eq.~\eqref{eq:candidates}}}
    \State \textcolor{nativeteal}{$\widehat{\mathcal T}_j\gets\operatorname{Top\text{-}}k\big(\{I_{j,n}\}_{n\in\mathcal C_j}\big)$}
      \Comment{\textcolor{nativeteal}{native score, Eq.~\eqref{eq:indexer}}}
  \EndFor
\EndFor
\State \Return $\{\widehat{\mathcal T}_j\}$ to the Sparse MLA through the native DSA interface
\end{algorithmic}
\end{algorithm}

\textbf{Key visibility and prefix consistency.}
The near window gives the first: every candidate of a position lies in that position's own
prefix. The second holds per block rather than per position. Writing
$\widehat{\mathcal T}_j(1{:}m)$ for the selection at $j$ when the model runs on the first
$m$ tokens, and $G$ for the largest group width in use,
\[
\underbrace{\mathcal C_j \subseteq \{1,\dots,j\}}_{\text{key visibility}},
\qquad
\underbrace{\widehat{\mathcal T}_j(1{:}m)=\widehat{\mathcal T}_j(1{:}b_j)
  \ \ \text{for all } m\ge b_j}_{\text{prefix consistency up to } b_j},
\qquad
b_j = G\big(\lfloor j/G\rfloor+1\big)-1 .
\]
Strict prefix consistency would read $b_j=j$. GroupIndex gives the weaker form because the
surrogate query aggregates all $g$ members of a group (Eq.~\eqref{eq:agg}), so a later
token of $j$'s group can change the shared set $A$, and with it $j$'s selection wherever
$A$ misses part of $j$'s native top-$k$. The influence passes only through $A$, since $j$
re-ranks its candidates with its own native query.

Groups are aligned to absolute positions, so $b_j$ is fixed by the position alone and the
deployment cases follow from it.

\begin{center}
\small
\begin{tabular}{l p{0.60\textwidth}}
\toprule
\textbf{Case} & \textbf{Effect on the selections before a block} \\
\midrule
Prefilling a complete prompt & None. The output depends only on the prompt, which is given
at once, and tokens generated while decoding select with the native indexer. \\
Chunked prefill & None. SGLang ends chunks on KV-cache pages of 256 tokens, a multiple of
$G$, so no group is ever split. \\
Reusing a cached prefix & None. SGLang and vLLM reuse whole pages, so a reused prefix ends
on a block boundary and equals a fresh prefill of it. \\
\midrule
Teacher-forced likelihood scoring & Not supported, since the logits at a position must not
depend on the tokens after it. \\
\bottomrule
\end{tabular}
\end{center}

Appendix~\ref{app:deploy-engine} measures both properties in the serving engine.

\subsection{Earlier blocks are unaffected in the serving engine}
\label{app:deploy-engine}

We test both properties of Appendix~\ref{app:deploy} in SGLang, with chunked prefill of
8{,}192 tokens and prefix caching disabled. The engine is not bit-reproducible from run to
run, for the native DSA indexer as well, so every comparison is made within one prefill
pass. Once GroupIndex has written its selection at each of the 21 indexer layers, we
recompute it twice for every cut inside the current chunk: with identical inputs
(control), and after randomly permuting everything from the cut onwards, that is the
hidden states, queries and head weights of those positions and the compressed keys they
form (perturbed). We then compare the 512 selected keys and the candidate sets of every
position before the cut; earlier chunks are computed before any later token is read and so
are unaffected by construction. The data are 20 test documents (books and code
repositories, Appendix~\ref{app:abl-protocol}) at each of six lengths from 32K to beyond
512K tokens, 160 cuts of each kind per length, under both $g=16$ with $c=2048$ and the
per-layer plan of Table~\ref{tab:main}.

\textbf{No token after a block changes earlier selections.} With cuts at block boundaries,
the perturbed rate matches the control rate:

\begin{center}
\small
\begin{tabular}{l c c}
\toprule
Changed (position, layer) pairs, per million & $g=16$, $c=2048$ & Per-layer plan \\
\midrule
Inputs after a block boundary permuted & 3.9 (298 of 75.6M) & 85 (5{,}545 of 65.1M) \\
Identical inputs (control)             & 3.9 (298 of 75.6M) & 84 (5{,}460 of 65.1M) \\
\bottomrule
\end{tabular}
\end{center}

What remains is tie-breaking by scan order in the top-$k$ kernel: at $g=16$ every changed
pair swaps one key, whose native top-$p$ mass has a median of zero and never exceeds
0.33\%.

\textbf{Within a block the influence is small.} Cuts inside a group measure how much its
later members change the selections of its earlier ones, weighting keys by the native
indexer probability as in Eq.~\eqref{eq:coverage}. Ranges run over the six lengths and grow
with context:

\begin{center}
\small
\begin{tabular}{l c c}
\toprule
Earlier members of the cut's group & $g=16$, $c=2048$ & Per-layer plan \\
\midrule
Selected keys that change       & 2.0--6.8\%  & 0.2--3.3\% \\
Their share of the native mass  & 0.55--1.9\% & 0.07--0.93\% \\
Drop in top-$p$ coverage        & 0.4--1.0 points & at most 0.3 points \\
\bottomrule
\end{tabular}
\end{center}

By mass the change is about a third of what it is by count, so the keys that move come
mostly from the low-scoring tail. A random permutation of everything after the cut is also
harsher than any real edit, and positions before the cut's group change no more often than
under control.

\textbf{Chunk size does not change the grouping.} At $g=16$ and $c=2048$ on 20 documents
of 128K and 512K tokens, the windows, their causal limits and the native fallback are
identical at chunk sizes of 4K, 6K and 8K in all 46.1M (window, layer) pairs beyond 32K
tokens. Re-chunking a pass changes selections only as often as recomputing it unchanged,
once its activations are held fixed:

\begin{center}
\small
\begin{tabular}{l cccc}
\toprule
Changed (position, layer) pairs, per million & 2K & 4K & 6K & 8K \\
\midrule
Same activations                           & 5.2 & 5.2 & 5.6 & 5.1 \\
Surrogate projections recomputed per chunk & 30  & 30  & 18  & 5.1 \\
\bottomrule
\end{tabular}
\end{center}

Every change in the first row is a tie at rank $c$; 8K is the original chunking, recomputed
as is. Recomputing the projections over fewer rows changes the last bits of their bf16
GEMM, as it would for any GEMM in the model, and each resulting change swaps one key
carrying at most 0.8\% of the native mass. Below 32K tokens, where layers fall back to the
native indexer chunk by chunk, the end of the fallback can move by less than one chunk,
and both sides of it stay causal.

\section{Loss design}
\label{app:loss}

GroupIndex trains with the pointwise BCE of Eq.~\eqref{eq:loss}, and along the way we
tried several auxiliary losses and alternative training objectives. Two refinements act
on the keys near the cut, where the union is won or lost, and full-field distillation
replaces or supplements the membership labels with the dense indexer's score field.
Neither refinement improves coverage by as much as a point, and a pairwise loss trained
on its own collapses, so the training signal comes from the membership labels.

\subsection{Membership labels carry the signal}
\label{app:loss-principle}

The candidate set is taken by rank, not by threshold, so whether the union fits depends
only on the order of the few keys that compete near the cut. Matching the native score
field would spend capacity on the order of keys far from the cut, so the pointwise BCE
of Eq.~\eqref{eq:loss} supervises only membership in the union $U$, through three roles
for the sampled keys. Incumbents $\mathcal P=U$ are the positives, the keys some
position selects natively, contenders $\mathcal N$ are the non-union keys that the
current Surrogate Indexer scores highest and serve as the negatives, and borderline keys
$\mathcal B$ fall just past a position's top-$k$, at native ranks $k{+}1$ to $2k$, and
stay out of the loss.

Membership labels carry the training signal on their own. The pointwise BCE alone lifts
coverage over step~0 at every layer, whereas the pairwise term trained without it falls
below step~0 with either source of negatives, by 42 to 56 points of top-$p$ coverage
when they are mined (Table~\ref{tab:abl-loss}). An ordering constraint leaves the scale
of the scores free, and the collapse is consistent with the pointwise term anchoring
every score to one absolute scale. The refinements of Appendix~\ref{app:abl-loss} build
on this anchor and add little to it.

\begin{table}[htbp]
\centering
\caption{\textbf{The reported runs use only the pointwise BCE; the pairwise term
alone collapses.} Top-$p$ gain over step~0 at $g{=}16$ and $c{=}4096$, top-$k$ in
parentheses (Appendix~\ref{app:abl-protocol}). The last row is the change from that
BCE baseline when borderline keys count as negatives.}
\label{tab:abl-loss}
\begingroup
\setlength{\tabcolsep}{6pt}
\setlength{\aboverulesep}{0pt}
\setlength{\belowrulesep}{0pt}
\renewcommand{\arraystretch}{1.35}
\small
\begin{tabular}{ll ccc}
\toprule
\textbf{Negatives} & \textbf{Loss} & \textbf{L0} & \textbf{L10} & \textbf{L19} \\
\midrule
 & Step 0 & 89.54 (88.02) & 94.47 (90.43) & 95.49 (92.03) \\
\midrule
\multirow{2}{*}{Mined}
  & Pointwise only & $+$8.70 ($+$9.58)   & $+$4.22 ($+$6.56)   & $+$3.64 ($+$6.00) \\
  & Pairwise only  & $-$46.40 ($-$52.68) & $-$42.08 ($-$55.01) & $-$55.54 ($-$68.17) \\
\midrule
\multirow{2}{*}{Random}
  & Pointwise only & $+$8.68 ($+$9.54)   & $+$4.21 ($+$6.53)   & $+$3.64 ($+$6.00) \\
  & Pairwise only  & $-$43.68 ($-$50.19) & $-$11.52 ($-$16.32) & $-$5.58 ($-$9.59) \\
\midrule
\multicolumn{2}{l}{Borderline as negatives ($\Delta$)}
  & $+$0.01 ($-$0.02) & $-$0.04 ($-$0.09) & $-$0.00 ($-$0.04) \\
\bottomrule
\end{tabular}
\endgroup
\end{table}

\subsection{Refinements near the cut are nearly neutral}
\label{app:abl-loss}

The first refinement is online hard-negative mining. A non-union key drawn at random
usually scores far below the cut and teaches the surrogate little about the keys that
actually compete with the union, so the contenders are the keys that the current
Surrogate Indexer scores highest within a random pool (Table~\ref{tab:hparams}). With
the pointwise BCE, mined negatives and the whole random pool reach the same coverage
(Table~\ref{tab:abl-loss}).

The second is borderline exemption. A key just past a position's top-$k$ can carry the
same native score as the last key selected, and at the training budget the band fits
beside the union, so labeling it negative would teach a separation that the native
indexer does not make. Counting the band as negatives instead barely moves coverage, as
the last row of Table~\ref{tab:abl-loss} shows.

At the reported budget both refinements are nearly neutral. Each changes top-$p$
coverage by at most 0.04 points at $c=4096$, close to the difference of at most 0.01
between two runs of the same configuration. Both stay far below the joint-training
gains of Table~\ref{tab:abl-agg-backbone}, so they are safe choices rather than sources
of the gain.

Mining matters more as the budget tightens. At $c=2048$ it changes top-$p$ coverage by
up to 0.19 points, above the difference of at most 0.04 between two runs at that
budget, and it gains more again in contexts beyond 256K, while borderline exemption
stays near that noise. We read this as the cut mattering more when it is crowded, since
the contenders that mining selects then compete for fewer slots. The pattern fits its
rationale, but the gain stays within a few tenths of a point at either budget.

\subsection{Full-field distillation matches at a higher cost}
\label{app:kd}

Full-field distillation is the natural alternative to membership labels, since it
passes the surrogate the dense indexer's graded scores rather than a binary label per
key. It distills~\citep{kd} that score field into the surrogate by regressing the
teacher's normalized scores over every visible key, more than 100K per
window, whereas the losses above score about 7K sampled keys per window. Under matched
conditions, with the same surrogate parameterization, validation windows, steps, batch
size and learning rate, it differs by $-0.55$ to $+0.33$ points of top-$k$ coverage
across three layers from a membership-label arm that adds a pairwise hinge over
incumbent and contender pairs to the BCE, within the paired 95\% interval
(Table~\ref{tab:app-kd-matched}). The distillation variant trains on far fewer
documents, which does not change coverage at this step budget.

\begin{table}[htbp]
\centering
\caption{\textbf{Under matched conditions, full-field distillation and BCE $+$ pair
are within noise.} Top-$k$ coverage (\%), where $\Delta$ is BCE $+$ pair minus
distillation and the paired 95\% interval is $\pm$1.06.}
\label{tab:app-kd-matched}
\begingroup
\setlength{\tabcolsep}{6pt}
\setlength{\aboverulesep}{0pt}
\setlength{\belowrulesep}{0pt}
\renewcommand{\arraystretch}{1.35}
\small
\begin{tabular}{l cccc}
\toprule
\textbf{Layer} & \textbf{Step 0} & \textbf{BCE $+$ pair}
  & \textbf{Full-field distillation} & $\Delta$ \\
\midrule
L10 & 92.17 & 97.27 & 96.98 & $+$0.29 \\
L11 & 91.83 & 97.13 & 96.58 & $+$0.55 \\
L14 & 93.23 & 96.94 & 97.27 & $-$0.33 \\
\bottomrule
\end{tabular}
\endgroup
\end{table}

Distillation is also costlier and more sensitive to the learning rate. Scoring every
visible key makes it train about an order of magnitude slower, and at the lower learning
rate it gains 0.59 points on L10 against 1.28 for BCE $+$ pair
(Table~\ref{tab:app-kd-lr}). That comparison is shorter, 3{,}000 steps evaluated on 32
windows of one held-out document with different training documents for the two
variants, and at the higher learning rate the two stay close.

\begin{table}[htbp]
\centering
\caption{\textbf{At the lower learning rate, distillation falls behind on L10.}
Top-$k$ coverage (\%), with the gain over step~0 in parentheses.}
\label{tab:app-kd-lr}
\begingroup
\setlength{\tabcolsep}{6pt}
\setlength{\aboverulesep}{0pt}
\setlength{\belowrulesep}{0pt}
\renewcommand{\arraystretch}{1.35}
\small
\begin{tabular}{l c cc}
\toprule
\textbf{Loss} & \textbf{Learning rate} & \textbf{L0} & \textbf{L10} \\
\midrule
Step 0                  & --        & 84.56            & 96.47 \\
\midrule
BCE $+$ pair            & $10^{-5}$ & 95.00 ($+$10.43) & 97.75 ($+$1.28) \\
                        & $10^{-4}$ & 96.31 ($+$11.75) & 98.06 ($+$1.59) \\
\midrule
Full-field distillation & $10^{-5}$ & 94.99 ($+$10.43) & 97.07 ($+$0.59) \\
                        & $10^{-4}$ & 96.41 ($+$11.86) & 98.30 ($+$1.81) \\
\bottomrule
\end{tabular}
\endgroup
\end{table}

As an auxiliary term, distillation helps little. Added on top of that arm it gains less
than a point of coverage, and the dense signal falls mostly on keys far from the cut,
so it buys no coverage that membership labels miss. The reported runs train without
distillation.

\section{Experimental protocol}
\label{app:exp-more}

\subsection{Benchmarks and baselines}
\label{app:exp-setup}

Run-to-run noise decides what each benchmark can separate
(Table~\ref{tab:benchmarks}). Only RULER resolves differences among methods that stay
close to dense accuracy, and its threshold is calibrated at 512K rather than 64K. On
the other two no surrogate-based method falls below the dense indexer by more than the
noise, so they show only that accuracy is kept. Lengths in the headers of
Table~\ref{tab:main} are average prompt lengths after truncation, with 1K = 1024 tokens.

\begin{table}[htbp]
\centering
\caption{\textbf{Run-to-run noise decides what each benchmark can separate.} Settings of
the three benchmarks, with the noise measured by repeated runs.}
\label{tab:benchmarks}
\begingroup
\setlength{\tabcolsep}{5pt}
\setlength{\aboverulesep}{0pt}
\setlength{\belowrulesep}{0pt}
\renewcommand{\arraystretch}{1.3}
\footnotesize
\begin{tabular}{@{}l p{3.3cm} p{4.3cm} p{2.9cm}@{}}
\toprule
\textbf{Benchmark} & \textbf{Content} & \textbf{Context and samples} & \textbf{Run-to-run noise} \\
\midrule
RULER        & 13 tasks
             & 64K to 512K tokens, 100 samples per task
             & lossless if the average moves by at most 0.2 at 512K \\
LongBench-v2 & short, medium and long by word count
             & middle-truncated to 512K tokens, 47 of the 108 long prompts shortened
             & about 2 points per length bucket \\
LongMemEval  & S with the full history, M with the most recent sessions
             & within a 512K budget, accuracy over 500 questions
             & $\pm$2.7 points \\
\bottomrule
\end{tabular}
\endgroup
\end{table}

The baselines of \S\ref{sec:exp-setup} need three notes. Our IndexCache reimplementation
is training-free, $g$ counts layers there, and its Reuse variant runs at $c=512$ with a
speedup capped at 21/6, since only 6 of the 21 indexer layers score. PIVOT-Refine keeps
the mean-pooled surrogate, so its coverage is that of step~0. Random and Recency list
the speedup of the training-free $g=4$ pipeline whose candidate source they replace,
and their own cost is lower.

\subsection{Protocol shared by the coverage results}
\label{app:abl-protocol}

Every coverage number follows one protocol unless its caption says otherwise. Coverage
is top-$p$ coverage at $c=4096$, with top-$k$ in parentheses, averaged over the 21
indexer layers and measured on 600 held-out windows, 100 in each of six length buckets
that double from 16K to beyond 512K tokens. Results are paired means within a group
width, since $g=32$ and $g=64$ share a collection of validation documents while $g=8$
and $g=16$ each have their own, and two runs of the same configuration differ by at
most 0.01 points of top-$p$ and 0.02 of top-$k$ coverage. Table~\ref{tab:layer-spec} is
the exception, its floors taken on 16 windows per bucket and on the harder of the two
deepest buckets, so they are not comparable with the worst-layer numbers of
Table~\ref{tab:abl-pooling} and Figure~\ref{fig:teaser}a.

\textbf{Data splits.} The validation windows serve checkpoint selection, the layer plan
and, unless stated otherwise, every coverage number. Test documents, disjoint from every
document used for training or validation, are used only for evaluation
(Appendices~\ref{app:deploy-engine} and~\ref{app:coverage-test}).

\begin{center}
\small
\begin{tabular}{l p{0.33\textwidth} p{0.22\textwidth} p{0.2\textwidth}}
\toprule
Split & Documents & Windows & Used for \\
\midrule
Training   & 900 per width & all, about 0.5M per width & training \\
Validation & 100 per width & 600 (100 per bucket); 96 (16 per bucket) for the plan & checkpoints, coverage, layer plan \\
Test       & 100 ProLong documents (48 books, 48 code repositories, 4 textbooks) and all 462 LongBench-v2 contexts & 600 for each set (100 per bucket) & evaluation only \\
\bottomrule
\end{tabular}
\end{center}

Step~0 is the Surrogate Indexer before training (\S\ref{sec:exp-setup}), and every gain
is measured from it. The worst layer is the one where GroupIndex scores lowest.
Coverage is not compared across budgets, since the evaluation keeps only windows with
more than $c$ visible keys, and each ablation changes one component of the reported
configuration at $g=16$ and $c=4096$, leaving the rest at its initialization.

\subsection{Training configuration and cost}
\label{app:cost}

Training reads only the cached data and needs little hardware. Each of the 21 Surrogate
Indexers trains on its own within about 3\,GB of GPU memory under the hyperparameters
of Table~\ref{tab:hparams}, and one trajectory yields a checkpoint for each of $c=2048$
and $c=4096$, since the budget enters the choice of checkpoint and not the gradient.
Layer specialization trains nothing further. Collecting the data costs about six times
as much as training all four widths (Table~\ref{tab:cost}). Each collection caches
hidden states, compressed keys and native indexer scores for 1{,}000 long documents,
900 for training and 100 for validation, and every ablation reuses them.

\begin{table}[htbp]
\centering
\caption{\textbf{One configuration trains every layer, width and budget.} Training
hyperparameters of the reported configuration, with $k{=}512$.}
\label{tab:hparams}
\begingroup
\setlength{\tabcolsep}{6pt}
\setlength{\aboverulesep}{0pt}
\setlength{\belowrulesep}{0pt}
\renewcommand{\arraystretch}{1.25}
\small
\begin{tabular}{@{}l p{9.2cm}@{}}
\toprule
\textbf{Setting} & \textbf{Value} \\
\midrule
Initialization  & native scoring projections, $a=b=1/g$ \\
Optimizer       & AdamW per layer, no weight decay, gradient norm clipped to 1 \\
Learning rate   & $10^{-4}$ for the scoring projections, $10^{-2}$ for $a$ and $b$ \\
Schedule        & batches of 8 windows, 270K steps (five epochs) \\
Positives       & the union $U$ of the native top-$k$ sets \\
Negatives       & the 512 top-scored keys of a random pool of 4{,}096 keys outside $U$ and $\mathcal B$ \\
Borderline band & native ranks $k{+}1$ to $2k$, left out of the loss \\
Evaluation      & every 2{,}000 steps on the 600 validation windows \\
Checkpoints     & one per budget $c\in\{2048,4096\}$, the step whose top-$c$ holds the largest share of $U$ \\
\bottomrule
\end{tabular}
\endgroup
\end{table}

\begin{table}[htbp]
\centering
\caption{\textbf{Collecting the data costs about six times as much as training all four
widths.} GPU-hours on H20 GPUs, where $g{=}32$ and $g{=}64$ share one collection,
counted once. Training is given as single-GPU hours over all 270K steps and the
periodic evaluation.}
\label{tab:cost}
\begingroup
\setlength{\tabcolsep}{6pt}
\setlength{\aboverulesep}{0pt}
\setlength{\belowrulesep}{0pt}
\renewcommand{\arraystretch}{1.3}
\small
\begin{tabular}{l l r r}
\toprule
\textbf{Stage} & \textbf{Width} & \textbf{GPU-hours} & \textbf{Data (TB)} \\
\midrule
\multirow{4}{*}{Collection}
  & $g=8$  & 371                  & 1.65 \\
  & $g=16$ & 333                  & 2.91 \\
  & $g=32$ & \multirow{2}{*}{445} & \multirow{2}{*}{10.51} \\
  & $g=64$ &                      & \\
\midrule
\multirow{4}{*}{Training}
  & $g=8$  & 30.6 & -- \\
  & $g=16$ & 36.9 & -- \\
  & $g=32$ & 50.1 & -- \\
  & $g=64$ & 62.0 & -- \\
\midrule
\textbf{Total} & & \textbf{1{,}328} & \textbf{15.07} \\
\bottomrule
\end{tabular}
\endgroup
\end{table}

\section{Supplementary results}
\label{app:abl}

Section~\ref{sec:exp} makes five statements, and the results below back them in turn.
Accuracy depends mainly on the candidate set, end-to-end gains concentrate in long
contexts, the width limit lies in the representation, the two parts of the Surrogate
Indexer help mainly together, and layer specialization spends slack that a uniform plan
leaves unused. Per-layer coverage for
every setting closes the appendix as reference data (Appendix~\ref{app:coverage}).

\subsection{Accuracy depends mainly on the candidates}
\label{app:abl-source}

The accuracy of GroupIndex depends mainly on the candidates it proposes rather than on
the re-ranking inside them. With in-candidate re-ranking fixed and only the source of
candidates changed (Table~\ref{tab:abl-source}), learning adds 7.45 RULER points over
mean pooling at $g=16$, and reading content at all, even without training, is worth
about 31.6 points over random candidates. Random picks candidates uniformly and Recency
takes the keys nearest the causal boundary, yet Recency is the weakest source, below
Random at every length, which argues against the view that answers mostly sit near the
causal boundary. The re-ranker can only keep what the candidates contain, so the source
largely decides the accuracy.

\begin{table}[htbp]
\centering
\caption{\textbf{Candidates chosen without reading content trail GroupIndex by more than
35 RULER points.} Only the candidate source changes, at $c{=}2048$, and the content-free
sources were not evaluated offline. The PIVOT-Refine and GroupIndex rows repeat
Table~\ref{tab:abl-g-c}.}
\label{tab:abl-source}
\begingroup
\setlength{\tabcolsep}{6pt}
\setlength{\aboverulesep}{0pt}
\setlength{\belowrulesep}{0pt}
\renewcommand{\arraystretch}{1.35}
\small
\begin{tabular}{l ccc}
\toprule
\textbf{Candidate source} & \textbf{RULER}: AVG (512K) & \textbf{Coverage}: top-$p$ (top-$k$) & \textbf{Speedup} @\,512K \\
\midrule
DSA (baseline) & 92.68 (88.3) & 100 (100) & 1.00$\times$ \\
\midrule
\multicolumn{4}{l}{\textit{$g{=}8$}} \\
GroupIndex    & \textbf{92.48 (88.2)} & \textbf{98.53 (96.78)} & 5.65$\times$ \\
PIVOT-Refine  & 89.85 (83.0) & 95.19 (91.60) & 6.75$\times$ \\
Random        & 55.75 (43.7) & --            & 6.75$\times$ \\
Recency       & 48.95 (41.6) & --            & 6.75$\times$ \\
\midrule
\multicolumn{4}{l}{\textit{$g{=}16$}} \\
GroupIndex    & \textbf{92.38 (88.2)} & \textbf{96.74 (93.18)} & 8.80$\times$ \\
PIVOT-Refine  & 84.93 (75.6) & 93.04 (88.16) & 11.71$\times$ \\
Random        & 53.35 (39.3) & --            & 11.71$\times$ \\
Recency       & 48.15 (36.8) & --            & 11.71$\times$ \\
\bottomrule
\end{tabular}
\endgroup
\end{table}

The comparison favors the content-free sources, so their gaps are lower bounds. They
always fill every candidate slot, whereas the surrogate-based methods keep 918 to 2046
of the 2048 candidates after the causal cut. More candidates chosen blindly still lose
to fewer chosen by reading content, so the gap measures the value of the content rather
than of the budget.

\subsection{End-to-end gains concentrate in long contexts}
\label{app:e2e}

\begin{figure}[htbp]
\centering
\includegraphics[width=\textwidth]{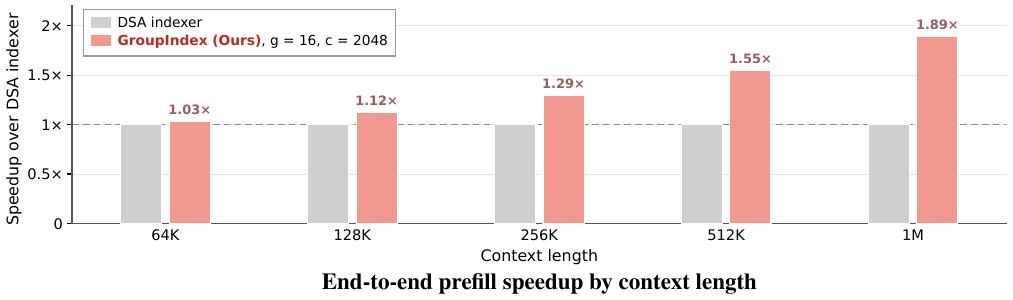}
\caption{\textbf{End-to-end prefill gains concentrate in long contexts.} Measured speedup
of the whole prefill over the DSA indexer for GroupIndex at $g{=}16$ and $c{=}2048$.}
\label{fig:e2e-length}
\end{figure}

The end-to-end gain of GroupIndex concentrates in long contexts because it rests on two
quantities that both grow with context. GroupIndex speeds up only the indexer's scoring
stage and leaves attention and the MoE layers as they are, so the share of prefill time
that the scoring stage takes caps the end-to-end gain. That share grows with the history
each chunk is scored against, and the kernel speedup grows with the history as well
(Figure~\ref{fig:speedup}a). Together they keep the gain below 1.3$\times$ up to 256K and
lift it to 1.89$\times$ at 1M for $g=16$ (Figure~\ref{fig:e2e-length}). Short prompts
also gain little because their first chunks have prefixes of at most $2c$ keys, which run
the native indexer directly (Appendix~\ref{app:deploy}). GroupIndex therefore pays off in
long-context prefill, which is also where prefill takes longest.

The layer-specialized plan of Figure~\ref{fig:speedup}b stays within a few hundredths of
$g=16$ at every length and reaches 1.92$\times$ at 1M, so the figure stands for both. Each
speedup is a ratio of latencies for requests that generate a single token, whose time is
almost all prefill. Latency is measured at the server on the eight H20 GPUs of
Section~\ref{sec:exp-setup} and taken as the median of five runs, or three at 1M.

\subsection{The width limit lies in the representation}
\label{app:abl-more}

What wider groups need is a better surrogate query, not more candidates. Averaged
coverage understates this, since top-$p$ coverage separates the two surrogates of
Table~\ref{tab:abl-g-c} by only about 3 points at every $g$, yet the keys the mean-pooled
surrogate misses are the ones that multi-key retrieval depends on, so at 512K most of the
RULER gap sits in the multi-key tasks. The gap also survives at equal speed, as
GroupIndex at $g=32$ runs slightly faster than PIVOT-Refine at $g=16$ and scores 12.1
points higher at 512K (Figure~\ref{fig:teaser}b). The gain from learning is therefore a
gain in what the surrogate retrieves, which a faster setting of the mean-pooled surrogate
does not match.

The budget, by contrast, is a weak lever for both quality and speed. Doubling $g$
accelerates the scoring stage by up to 1.56$\times$, against at most 1.26$\times$ for
halving $c$, and at equal speed a smaller $g$ with a smaller budget is the more accurate
choice, as $g=32$ with $c=2048$ beats $g=64$ with $c=4096$ at 512K
(Table~\ref{tab:abl-g-c}). Group width is therefore the knob for speed, and a larger
budget is worth its cost only where the union no longer fits
(Section~\ref{sec:exp-abl}).

\label{app:abl-pooling}No fixed pooling rule closes the gap. Because the query projection
is linear up to RMSNorm, pooling the hidden states or averaging the queries both amount
to mixing the members' own queries at preset weights, and the union asks for a maximum
over members, so max pooling is the natural fixed rule to try in place of the mean. It
does worse at every group width, and the shortfall grows with $g$
(Table~\ref{tab:abl-pooling}), with the same ordering when coverage is averaged over
layers and at $c=2048$, and on the 462 LongBench-v2 contexts, which lie outside the
domains the surrogate was trained on (panel~(c)). A coordinate-wise maximum assembles one query from different
members' extreme coordinates, which is not a maximum over members, so it does not
approximate the score the union needs. Learning is what closes the gap, and at $g=64$
GroupIndex closes 61\% of the gap between the mean and the capacity ceiling. Both pooling
rules keep the native weights, and the query variant averages the head weights, since
max-pooling those as well scores lower still.

\textbf{A Quest-style bound over the group.} Quest~\citep{quest} bounds attention scores
with the per-channel minima and maxima of a page of keys. Built over the $g$ queries of a
group instead, the bound reads, per head,
\[
UB_h(n)=\mathbf q_{\max,h}\cdot\mathbf k_n^{+}+\mathbf q_{\min,h}\cdot\mathbf k_n^{-}
=\underbrace{\mathbf m_h\cdot\mathbf k_n}_{\text{center}}
 +\underbrace{\mathbf r_h\cdot|\mathbf k_n|}_{\text{margin}}
\;\ge\;\max_{j\in G}\mathbf q_{j,h}\cdot\mathbf k_n ,
\]
where $\mathbf k^{+}$ and $\mathbf k^{-}$ are the positive and negative parts of the key,
$\mathbf m_h$ and $\mathbf r_h$ the center and half-width of the box spanned by the
group's queries, and keys are scored by $\sum_h \bar w_h\operatorname{ReLU}(UB_h(n))$. The
box spans the group rather than a page of keys, so $g$ is its only size, and keys keep
their native compression. Two choices give the four variants we report:
\begin{itemize}
\item \emph{Coordinates.} The box is built before or after the Hadamard transform, which
is orthogonal, so the bound holds either way and only its tightness differs.
\item \emph{Head weights.} $\bar w_h$ is the group mean of the head weights, or the
positive part of their maximum, which makes the score a strict upper bound on the union
score of Eq.~\eqref{eq:max}.
\end{itemize}
A fused kernel stacks $[\mathbf m_h,\mathbf r_h]$ and $[\mathbf k_n,|\mathbf k_n|]$ into
one GEMM of twice the inner dimension, so a Quest-style scan at width $2g$ costs what a
one-scan rule spends at width $g$. On an H20 with fp8 inputs after the transform, its
scoring stage at $g=8$ runs 3.65$\times$ faster than the dense indexer at 512K and
3.89$\times$ at 1M, against 3.66$\times$ and 3.72$\times$ for PIVOT-Refine at $g=4$.

The bound stays below mean pooling at every width, at twice its cost
(Table~\ref{tab:abl-pooling}). At matched cost, which pairs the bound at $g$ with the
one-scan rules at $g/2$, its best variant falls 20--36 points of worst-layer top-$p$
coverage below the best of them, and 26--42 points of top-$k$ coverage (panel b). The
margin is why. It tracks the magnitude of the key rather than what any member wants, and
it widens with $g$, since a wider box is a looser one:

\begin{center}
\small
\begin{tabular}{l cccc}
\toprule
L0, 256K--512K bucket, six windows, 64 heads & $g=8$ & $g=16$ & $g=32$ & $g=64$ \\
\midrule
Margin size, $\|\mathbf r_h\|/\|\mathbf m_h\|$          & 1.11 & 1.43 & 1.82 & 2.13 \\
Rank correlation of the margin with $\|\mathbf k_n\|_1$ & 0.81 & 0.87 & 0.91 & 0.93 \\
Rank correlation of the margin with $\max_j \mathbf q_{j,h}\cdot\mathbf k_n$ & 0.04 & 0.04 & 0.04 & 0.04 \\
\midrule
Rank correlation of $UB_h$ with $\max_j \mathbf q_{j,h}\cdot\mathbf k_n$ & 0.77 & 0.70 & 0.62 & 0.57 \\
\quad the same for the mean-pooled query & 0.86 & 0.83 & 0.78 & 0.75 \\
\bottomrule
\end{tabular}
\end{center}

The bound therefore ranks keys less faithfully than the mean it is meant to improve on,
and the gap widens with $g$. In the serving engine at 1M, the Quest-style bound at $g=8$
scores 75.03 on RULER, 11.79 points below PIVOT-Refine at $g=4$ at the same scan cost.

\textbf{Scoring every member first.} Rules that combine the members' scores after scoring
each of them need $g$ full scans per group and save nothing, so panel~(b) lists them only
as references. They separate the target from its approximations:
\begin{itemize}
\item \emph{The maximum of the members' scores}, the union score of Eq.~\eqref{eq:max},
beats their mean while the budget still holds most of the union, which is the diagnosis of
DefensiveKV~\citep{defensivekv}. The advantage shrinks as the union outgrows the budget and
reverses at $g=64$, where the mean scores 1.1 points higher.
\item \emph{The same maximum, taken after subtracting each member's own top-$k$
threshold}, ranks exactly the union first and reaches the ceiling whenever the budget
holds it. The raw maximum does not, since the members' scores live on different scales.
\end{itemize}
Membership in the union is the label GroupIndex is trained on
(Appendix~\ref{app:loss-principle}), and on the test documents at $c=2048$ it closes
71--76\% of the gap between mean pooling and the capacity ceiling at $g=8$ to 32, and
52\% at $g=64$.

\begin{table}[htbp]
\centering
\caption{\textbf{Max pooling is worse than the mean.} Worst-layer top-$p$ coverage,
top-$k$ in parentheses, in the 256K--512K bucket: (a) validation windows at
$c{=}4096$; (b) independent ProLong test documents and (c) all 462 LongBench-v2 contexts,
both at $c{=}2048$. Cost counts full-prefix scans
per query, so rules that score every member first cost 1 and serve only as references.
In (a) and (b) the worst layer is L0 throughout, except under top-$k$ in (b) at $g\ge 8$,
where it is L10 or L11.}
\label{tab:abl-pooling}
\begingroup
\setlength{\tabcolsep}{5pt}
\setlength{\aboverulesep}{0pt}
\setlength{\belowrulesep}{0pt}
\renewcommand{\arraystretch}{1.35}
\small
(a) Validation windows, $c{=}4096$\\[2pt]
\resizebox{\textwidth}{!}{%
\begin{tabular}{l c ccccc}
\toprule
\textbf{Surrogate} & \textbf{Cost} & $g{=}4$ & $g{=}8$ & $g{=}16$ & $g{=}32$ & $g{=}64$ \\
\midrule
Capacity ceiling & -- & 100.00 (100.00) & 100.00 (100.00) & 99.98 (99.97) & 95.40 (93.54) & 90.01 (87.52) \\
GroupIndex & $1/g$ & -- & 99.02 (98.69) & 96.07 (94.77) & 90.81 (88.42) & 84.23 (81.77) \\
\midrule
Mean pooling (PIVOT-Refine) & $1/g$ & 94.05 (93.02) & 88.53 (86.98) & 80.95 (79.00) & 77.87 (75.91) & 75.08 (73.25) \\
Max pooling, hidden states & $1/g$ & 92.71 (91.50) & 85.52 (83.56) & 77.05 (74.75) & 72.00 (69.51) & 68.30 (65.86) \\
Max pooling, queries & $1/g$ & 89.48 (87.95) & 79.47 (76.89) & 65.80 (62.17) & 56.18 (52.10) & 46.41 (42.50) \\
Quest-style, before Hadamard, mean $w$ & $2/g$ & 88.58 (85.76) & 79.11 (74.79) & 69.27 (64.18) & 61.94 (56.57) & 54.93 (49.83) \\
Quest-style, after Hadamard, mean $w$ & $2/g$ & 87.18 (84.12) & 77.39 (72.81) & 67.43 (62.04) & 60.79 (55.11) & 54.63 (49.10) \\
Quest-style, before Hadamard, max$^{+}$ $w$ & $2/g$ & 63.40 (57.45) & 48.27 (41.92) & 35.46 (30.15) & 26.92 (22.73) & 20.13 (17.43) \\
Quest-style, after Hadamard, max$^{+}$ $w$ & $2/g$ & 63.37 (56.88) & 47.09 (40.31) & 33.52 (28.00) & 25.85 (21.35) & 20.58 (17.34) \\
\bottomrule
\end{tabular}}

\vspace{6pt}
(b) Independent ProLong test documents, $c{=}2048$\\[2pt]
\resizebox{\textwidth}{!}{%
\begin{tabular}{l c ccccc}
\toprule
\textbf{Scoring a group's keys} & \textbf{Cost} & $g{=}4$ & $g{=}8$ & $g{=}16$ & $g{=}32$ & $g{=}64$ \\
\midrule
Capacity ceiling & -- & 100.00 (100.00) & 99.34 (96.03) & 91.39 (85.73) & 84.22 (78.34) & 78.51 (71.82) \\
Max of members' scores, Eq.~\eqref{eq:max} & 1 & 97.55 (96.71) & 92.53 (86.49) & 84.96 (77.98) & 75.93 (69.50) & 67.85 (60.95) \\
Mean of members' scores & 1 & 92.53 (90.63) & 85.36 (80.51) & 77.55 (74.44) & 72.22 (69.45) & 68.97 (63.69) \\
Max after per-member thresholds & 1 & 100.00 (100.00) & 99.13 (95.69) & 89.42 (82.70) & 79.17 (72.25) & 70.20 (64.03) \\
\midrule
GroupIndex & $1/g$ & -- & 94.46 (88.92) & 87.33 (80.74) & 80.38 (73.69) & 73.08 (66.88) \\
Mean pooling (PIVOT-Refine) & $1/g$ & 89.75 (87.79) & 82.44 (79.59) & 74.50 (73.63) & 70.09 (68.69) & 67.08 (62.46) \\
Max pooling, hidden states & $1/g$ & 87.40 (84.98) & 78.33 (57.84) & 69.06 (46.88) & 63.76 (38.61) & 59.70 (38.97) \\
Max pooling, queries & $1/g$ & 82.15 (78.97) & 66.82 (60.48) & 50.93 (42.94) & 38.32 (29.06) & 30.48 (8.16) \\
Quest-style, before Hadamard, mean $w$ & $2/g$ & 80.75 (75.77) & 70.17 (62.13) & 59.87 (51.55) & 51.06 (42.48) & 43.92 (31.44) \\
Quest-style, after Hadamard, mean $w$ & $2/g$ & 79.21 (73.89) & 68.71 (58.35) & 58.77 (47.05) & 50.90 (38.50) & 44.78 (28.27) \\
Quest-style, before Hadamard, max$^{+}$ $w$ & $2/g$ & 54.06 (46.88) & 39.57 (32.19) & 27.34 (21.67) & 18.35 (15.12) & 12.91 (12.49) \\
Quest-style, after Hadamard, max$^{+}$ $w$ & $2/g$ & 54.36 (46.51) & 38.96 (27.12) & 26.04 (17.50) & 18.04 (12.36) & 13.48 (10.15) \\
\bottomrule
\end{tabular}}

\vspace{6pt}
(c) All 462 LongBench-v2 contexts, $c{=}2048$\\[2pt]
\begin{tabular}{l c ccc}
\toprule
\textbf{Scoring a group's keys} & \textbf{Cost} & $g{=}8$ & $g{=}16$ & $g{=}32$ \\
\midrule
Capacity ceiling & -- & 99.01 (96.03) & 90.34 (85.65) & 82.49 (77.62) \\
Max of members' scores, Eq.~\eqref{eq:max} & 1 & 91.54 (86.05) & 82.96 (77.56) & 73.44 (65.64) \\
Mean of members' scores & 1 & 84.28 (80.49) & 75.88 (74.61) & 69.62 (65.90) \\
Max after per-member thresholds & 1 & 98.79 (95.70) & 88.09 (82.50) & 77.30 (69.12) \\
\midrule
GroupIndex & $1/g$ & 93.21 (88.56) & 85.24 (80.41) & 77.47 (71.94) \\
Mean pooling (PIVOT-Refine) & $1/g$ & 80.50 (79.53) & 72.73 (73.78) & 67.41 (63.99) \\
Max pooling, hidden states & $1/g$ & 76.34 (57.65) & 67.50 (46.60) & 60.97 (56.77) \\
\bottomrule
\end{tabular}
\endgroup
\end{table}

\subsection{The two parts help mainly together}
\label{app:abl-joint}

The head-wise query aggregation and the scoring projections pay off mainly together, as
Section~\ref{sec:method-surrogate} argues. Their interaction, the joint gain minus both
single-part gains, measures how much of the joint gain neither part delivers alone.
Under top-$k$ coverage it reaches 4.62 points at L10 and turns negative at L0, at
$-1.17$, the same pattern as under top-$p$ coverage (Table~\ref{tab:abl-agg-backbone}).
Deep layers thus need both parts, whereas the shallowest layer does not.

The interaction grows with context in the deep layers, while in the shallowest one it
stays negative and falls further (Table~\ref{tab:abl-joint-len}). Beyond 256K the joint gain at L10 reaches 7.03 points
against at most 1.85 for either part alone, whereas at L0, where neighboring queries
differ mostly in lexical and positional cues that reweighting can capture, either part
alone recovers more than half of the joint gain. Training both parts matters most in
deep layers at long context, and a recipe that trains only one part would lose most of
the gain exactly there.

\begin{table}[htbp]
\centering
\caption{\textbf{Beyond 256K the interaction grows in every deep layer.} Top-$p$ gain
over step~0 at $g{=}16$ and $c{=}4096$, over all 600 windows as in
Table~\ref{tab:abl-agg-backbone} and over the 200 windows beyond 256K. Inter.\ $=$ Both
$-$ Agg.\ only $-$ Proj.\ only.}
\label{tab:abl-joint-len}
\begingroup
\setlength{\tabcolsep}{6pt}
\setlength{\aboverulesep}{0pt}
\setlength{\belowrulesep}{0pt}
\renewcommand{\arraystretch}{1.35}
\small
\begin{tabular}{l cc ccc}
\toprule
  & \multicolumn{2}{c}{\textbf{Shallow}} & \multicolumn{3}{c}{\textbf{Deep}} \\
\cmidrule(lr){2-3}\cmidrule(lr){4-6}
  & L0 & L4 & L10 & L11 & L19 \\
\midrule
\multicolumn{6}{l}{\textit{All windows}} \\
Agg.\ only  & $+$5.43  & $+$1.76 & $+$0.53 & $+$0.19 & $+$1.07 \\
Proj.\ only & $+$4.79  & $+$2.16 & $+$1.11 & $+$0.61 & $+$1.22 \\
Both        & $+$8.72  & $+$4.00 & $+$4.24 & $+$2.91 & $+$3.64 \\
Inter.      & $-$1.50  & $+$0.08 & $+$2.61 & $+$2.11 & $+$1.35 \\
\midrule
\multicolumn{6}{l}{\textit{Beyond 256K}} \\
Agg.\ only  & $+$9.46  & $+$2.92 & $+$0.88 & $+$0.20 & $+$1.84 \\
Proj.\ only & $+$8.54  & $+$3.62 & $+$1.85 & $+$1.01 & $+$2.03 \\
Both        & $+$15.45 & $+$6.63 & $+$7.03 & $+$4.90 & $+$6.34 \\
Inter.      & $-$2.55  & $+$0.10 & \textbf{\boldmath$+$4.31} & \textbf{\boldmath$+$3.70}
  & \textbf{\boldmath$+$2.46} \\
\bottomrule
\end{tabular}
\endgroup
\end{table}

\subsection{Layer specialization spends unused slack}
\label{app:layer-spec}

Layer specialization gains by spending the coverage that a uniform plan leaves unused on
its easy layers. The per-layer plan of Table~\ref{tab:layer-spec} takes each uniform
plan's worst-layer coverage as the floor and solves the cheapest per-layer plan
$(g_\ell, c_\ell)$ that meets it, choosing each layer's setting from $g \in
\{8,16,32,64\}$ and $c \in \{2048,4096\}$. Coverage there is top-$p$ coverage on 16
windows per bucket, taking the harder of the two deepest length buckets. That floor is
not the 100-window, 256K--512K single-bucket worst-layer coverage of
Table~\ref{tab:abl-pooling} and Figure~\ref{fig:teaser}a. Both speedup columns are
scoring-stage speedups over the dense indexer at 512K, obtained by summing per-layer
kernel latency profiled on an H20 rather than by timing the whole chain. The uniform
rows use $c=4096$, unlike the fixed-$g$ configurations of Table~\ref{tab:main}, and the
plan in Table~\ref{tab:main} uses the round floor of 96.00\% and reaches
10.66$\times$ on the same per-layer cost table. Table~\ref{tab:layer-spec-2k}
repeats the comparison at $c=2048$, the budget of those fixed-$g$ configurations, and
there the gain grows with the floor that the per-layer plan must meet.

\begin{table}[htbp]
\centering
\caption{\textbf{With uniform plans at $c{=}2$K, the gain of per-layer plans grows with the
floor they must meet.} Same layout as Table~\ref{tab:layer-spec}, and the $g{=}64$ row
repeats its last row.}
\label{tab:layer-spec-2k}
\begingroup
\setlength{\tabcolsep}{6pt}
\setlength{\aboverulesep}{0pt}
\setlength{\belowrulesep}{0pt}
\renewcommand{\arraystretch}{1.35}
\small
\begin{tabular}{l c c c c}
\toprule
\textbf{Uniform plan} & \textbf{Floor} & \textbf{Uniform} & \textbf{Per-layer} & \textbf{Gain} \\
\midrule
$g{=}8$,  $c{=}2$K & 92.66 & 5.65$\times$  & 12.11$\times$ & $+$114.2\% \\
\textbf{\boldmath $g{=}16$, $c{=}2$K} & \textbf{88.43} & \textbf{8.79$\times$}
  & \textbf{13.13$\times$} & \textbf{\boldmath$+$49.3\%} \\
$g{=}32$, $c{=}2$K & 77.75 & 12.14$\times$ & 14.96$\times$ & $+$23.3\% \\
$g{=}64$, $c{=}2$K & 71.46 & 15.14$\times$ & 15.14$\times$ & 0.0\% \\
\bottomrule
\end{tabular}
\endgroup
\end{table}

\begin{figure}[htbp]
\centering
\includegraphics[width=\textwidth]{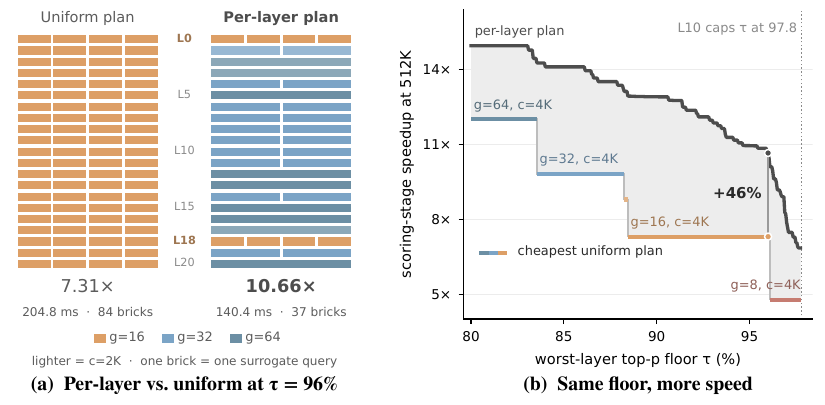}
\caption{\textbf{Per-layer plans stay faster than uniform ones at every floor.} Each row
in (a) is one indexer layer and each brick one surrogate query per 64 positions.
Speedups are for the scoring stage on an H20 at 512K.}
\label{fig:layer-spec}
\end{figure}

The per-layer plan is never slower than the cheapest uniform plan that meets the same
floor, at any floor (Figure~\ref{fig:layer-spec}), and no plan of either kind exists
above 97.81\%, the best coverage any setting reaches on L10 and the floor of the top
row of Table~\ref{tab:layer-spec}. At the lowest floor every
layer can take the cheapest setting, so the per-layer plan collapses onto the uniform
one, as the row below the rule of Table~\ref{tab:layer-spec} confirms. The slack it
spends is the spread between layers of Appendix~\ref{app:coverage}, and at $\tau=96\%$
the plan gives the hardest layer, L0, $g=16$ and the easiest, L17, $g=64$.

\subsection{Per-layer coverage}
\label{app:coverage}

Per-layer coverage backs the layer-level statements above, and the mean rows of the
width tables reproduce the averages of Table~\ref{tab:abl-g-c}.
Tables~\ref{tab:cov-layer-g-p} and~\ref{tab:cov-layer-g-k} give top-$p$ and top-$k$
coverage at the four widths, averaged over all six length buckets, and
Tables~\ref{tab:cov-layer-len-p} and~\ref{tab:cov-layer-len-k} split the $g=16$ columns
into the four buckets from 64K upward, which cover the lengths of the RULER results.
Each cell reads step~0 $\to$ checkpoint followed by the gain, with the checkpoint saved
for that budget, under the shared protocol of Appendix~\ref{app:abl-protocol}.

\label{app:coverage-g}Difficulty is a property of the layer. The layers keep nearly the
same order at every width and under both measures, with Spearman correlations of at
least 0.89 between any two widths, and the lowest layer is L0 in seven of the eight
top-$p$ columns and L10 or L11 in seven of the eight top-$k$ columns. This is the
stability that O5 reads from Figure~\ref{fig:motivation}c, here for every width, both
budgets and both measures, and these hard layers set the worst-layer floors that layer
specialization must meet (Appendix~\ref{app:layer-spec}).

Training lifts every layer and gains most where step~0 is lowest, as the bold gains
mark. The spread of top-$p$ coverage across layers thus narrows from 10.4 points at
step~0 to 1.7 at $g=16$ and $c=4096$, yet the spread that remains grows about fivefold
from $g=16$ to $g=64$ at that budget. Wider groups leave more room between the easy and
the hard layers, and that room is what the per-layer plan spends.

\label{app:coverage-len}Coverage falls with context length, and training gains grow with
it. The mean rows fall from bucket to bucket at both budgets, top-$k$ faster than
top-$p$, and at $c=2048$ every layer except L0 has its lowest checkpoint top-$p$ coverage
in the longest bucket. Training gains most where the mean-pooled surrogate loses most, as
the mean top-$p$ coverage at $c=4096$ rises from 93.3 to 98.5 in the longest bucket, more
than twice the gain of the 64K--128K bucket. The hard layers stay hard at every length,
since at $c=2048$ L0 is the lowest layer of every bucket under top-$p$ coverage and L0 or L11 under top-$k$.

\subsection{Coverage transfers to independent documents}
\label{app:coverage-test}

The coverage reported elsewhere is measured on the validation windows, which also select
the checkpoints and the layer plan (Appendix~\ref{app:abl-protocol}). On the independent
test documents every configuration of Table~\ref{tab:abl-g-c} stays within 0.5 points of
its validation coverage under top-$p$ and 0.8 under top-$k$, and no difference is
significant (Table~\ref{tab:cov-test}). Outside the training domains the drop reaches 1.5
points, but the untrained native queries lose as much there, so the checkpoints show no
sign of selection bias.

\begin{table}[htbp]
\centering
\caption{\textbf{Table~\ref{tab:abl-g-c} on independent documents.} Top-$p$ coverage,
top-$k$ in parentheses, averaged over the 21 indexer layers. LongBench-v2 is split by
whether the context falls in a training domain.}
\label{tab:cov-test}
\begingroup
\setlength{\tabcolsep}{6pt}
\setlength{\aboverulesep}{0pt}
\setlength{\belowrulesep}{0pt}
\renewcommand{\arraystretch}{1.3}
\small
\begin{tabular}{l cc cc}
\toprule
\multirow{2}{*}{\textbf{Configuration}} & \multirow{2}{*}{\textbf{Validation}}
  & \multirow{2}{*}{\textbf{Test ProLong}} & \multicolumn{2}{c}{\textbf{LongBench-v2}} \\
\cmidrule(lr){4-5}
  & & & \textbf{training domains} & \textbf{other domains} \\
\midrule
$g{=}8$,  $c{=}4096$ & 99.83 (99.64) & 99.80 (99.57) & 99.83 (99.64) & 99.71 (99.42) \\
$g{=}16$, $c{=}4096$ & 99.40 (98.73) & 99.36 (98.66) & 99.38 (98.73) & 99.14 (98.29) \\
$g{=}32$, $c{=}4096$ & 98.69 (97.34) & 98.54 (97.09) & 98.56 (97.16) & 98.09 (96.36) \\
$g{=}64$, $c{=}4096$ & 97.29 (95.04) & 97.03 (94.62) & 96.92 (94.44) & 96.46 (93.71) \\
\midrule
$g{=}8$,  $c{=}2048$ & 98.53 (96.78) & 98.39 (96.50) & 98.46 (96.67) & 98.13 (96.09) \\
$g{=}16$, $c{=}2048$ & 96.74 (93.18) & 96.66 (93.09) & 96.65 (93.09) & 96.21 (92.32) \\
$g{=}32$, $c{=}2048$ & 95.00 (89.98) & 94.69 (89.48) & 94.66 (89.44) & 93.91 (88.17) \\
$g{=}64$, $c{=}2048$ & 92.78 (86.73) & 92.29 (85.99) & 92.09 (85.66) & 91.32 (84.47) \\
\bottomrule
\end{tabular}
\endgroup
\end{table}

\textbf{The layer plan on independent documents.} Under the long-context statistic of
Appendix~\ref{app:abl-protocol}, with 95\% confidence intervals from a bootstrap over
documents:

\begin{center}
\small
\resizebox{\textwidth}{!}{%
\begin{tabular}{l ccc}
\toprule
Per-layer plan of Table~\ref{tab:main} & Test ProLong & LongBench-v2, training domains & LongBench-v2, other domains \\
\midrule
Worst layer   & 96.6 $[96.1, 97.0]$ & 95.4 $[94.4, 96.3]$ & 94.4 $[92.7, 95.3]$ \\
Mean of the 21 layers & 97.7 & 97.5 & 96.4 \\
\bottomrule
\end{tabular}}
\end{center}

\begin{table}[htbp]
\centering
\caption{\textbf{Training lifts every layer, and L0, the hardest, gains the most at every
width.} Top-$p$ coverage (\%) per layer, step~0 $\to$ checkpoint and the gain, on the 600
validation windows of each width. Bold marks gains of at least 5 points.}
\label{tab:cov-layer-g-p}
\begingroup
\setlength{\tabcolsep}{5pt}
\setlength{\aboverulesep}{0pt}
\setlength{\belowrulesep}{0pt}
\renewcommand{\arraystretch}{1.1}
\footnotesize
\begin{tabular}{l *{4}{r@{\hspace{3pt}}l}}
\toprule
\textbf{Layer} & \multicolumn{2}{c}{$g{=}8$} & \multicolumn{2}{c}{$g{=}16$} & \multicolumn{2}{c}{$g{=}32$} & \multicolumn{2}{c}{$g{=}64$} \\
\midrule
\multicolumn{9}{l}{\textit{$c{=}2048$}} \\
L0  & \covpair{88.7}{97.0} & \textbf{+8.3} & \covpair{82.9}{92.3} & \textbf{+9.4} & \covpair{79.9}{87.7} & \textbf{+7.8} & \covpair{77.5}{82.7} & \textbf{+5.2} \\
L1  & \covpair{97.8}{99.7} & +1.9 & \covpair{96.7}{99.1} & +2.4 & \covpair{95.6}{98.1} & +2.5 & \covpair{94.6}{97.0} & +2.4 \\
L2  & \covpair{98.4}{99.8} & +1.4 & \covpair{97.5}{99.3} & +1.8 & \covpair{96.7}{98.6} & +1.9 & \covpair{95.9}{97.6} & +1.7 \\
L3  & \covpair{97.9}{99.7} & +1.8 & \covpair{97.1}{99.1} & +2.0 & \covpair{96.7}{98.5} & +1.8 & \covpair{96.1}{97.8} & +1.7 \\
L4  & \covpair{94.1}{98.1} & +4.0 & \covpair{90.1}{95.1} & \textbf{+5.0} & \covpair{87.1}{91.9} & +4.8 & \covpair{84.3}{88.6} & +4.3 \\
L5  & \covpair{95.9}{98.8} & +2.9 & \covpair{94.1}{97.2} & +3.1 & \covpair{93.1}{95.9} & +2.8 & \covpair{91.7}{94.1} & +2.4 \\
L6  & \covpair{94.4}{97.9} & +3.5 & \covpair{92.5}{96.1} & +3.6 & \covpair{91.4}{94.7} & +3.3 & \covpair{90.0}{92.7} & +2.7 \\
L7  & \covpair{93.8}{97.9} & +4.1 & \covpair{91.6}{95.8} & +4.2 & \covpair{90.3}{94.0} & +3.7 & \covpair{88.7}{91.7} & +3.0 \\
L8  & \covpair{93.5}{98.0} & +4.5 & \covpair{91.2}{95.8} & +4.6 & \covpair{89.7}{93.8} & +4.1 & \covpair{87.8}{91.4} & +3.6 \\
L9  & \covpair{94.4}{98.2} & +3.8 & \covpair{92.5}{96.5} & +4.0 & \covpair{91.0}{94.9} & +3.9 & \covpair{89.4}{92.4} & +3.0 \\
L10 & \covpair{92.5}{97.4} & +4.9 & \covpair{89.3}{94.6} & \textbf{+5.3} & \covpair{87.0}{91.9} & +4.9 & \covpair{84.5}{87.6} & +3.1 \\
L11 & \covpair{94.4}{97.8} & +3.4 & \covpair{92.1}{95.6} & +3.5 & \covpair{90.6}{93.6} & +3.0 & \covpair{89.0}{90.7} & +1.7 \\
L12 & \covpair{96.4}{99.1} & +2.7 & \covpair{95.1}{97.9} & +2.8 & \covpair{94.6}{96.9} & +2.3 & \covpair{93.6}{95.5} & +1.9 \\
L13 & \covpair{96.8}{99.3} & +2.5 & \covpair{95.5}{98.3} & +2.8 & \covpair{94.7}{97.2} & +2.5 & \covpair{93.7}{95.9} & +2.2 \\
L14 & \covpair{93.6}{97.5} & +3.9 & \covpair{90.1}{94.6} & +4.5 & \covpair{87.2}{91.5} & +4.3 & \covpair{84.3}{87.8} & +3.5 \\
L15 & \covpair{95.4}{98.6} & +3.2 & \covpair{93.9}{97.2} & +3.3 & \covpair{92.9}{95.9} & +3.0 & \covpair{91.6}{94.1} & +2.5 \\
L16 & \covpair{96.9}{99.2} & +2.3 & \covpair{95.6}{98.1} & +2.5 & \covpair{94.8}{97.2} & +2.4 & \covpair{93.9}{95.7} & +1.8 \\
L17 & \covpair{99.7}{100.0} & +0.3 & \covpair{99.4}{99.9} & +0.5 & \covpair{99.1}{99.8} & +0.7 & \covpair{98.8}{99.6} & +0.8 \\
L18 & \covpair{93.2}{97.7} & +4.5 & \covpair{90.1}{95.1} & \textbf{+5.0} & \covpair{88.0}{92.6} & +4.6 & \covpair{85.8}{89.4} & +3.6 \\
L19 & \covpair{93.6}{98.0} & +4.4 & \covpair{90.8}{95.5} & +4.7 & \covpair{89.1}{93.3} & +4.2 & \covpair{87.3}{90.7} & +3.4 \\
L20 & \covpair{97.7}{99.6} & +1.9 & \covpair{95.9}{98.4} & +2.5 & \covpair{94.8}{97.1} & +2.3 & \covpair{93.4}{95.4} & +2.0 \\
\midrule
Mean & \covpair{95.2}{98.5} & +3.3 & \covpair{93.0}{96.7} & +3.7 & \covpair{91.6}{95.0} & +3.4 & \covpair{90.1}{92.8} & +2.7 \\
\midrule
\multicolumn{9}{l}{\textit{$c{=}4096$}} \\
L0  & \covpair{93.8}{99.7} & \textbf{+5.9} & \covpair{89.5}{98.3} & \textbf{+8.8} & \covpair{87.0}{95.7} & \textbf{+8.7} & \covpair{85.0}{91.6} & \textbf{+6.6} \\
L1  & \covpair{99.4}{100.0} & +0.6 & \covpair{98.9}{100.0} & +1.1 & \covpair{98.4}{99.8} & +1.4 & \covpair{97.9}{99.5} & +1.6 \\
L2  & \covpair{99.6}{100.0} & +0.4 & \covpair{99.3}{100.0} & +0.7 & \covpair{99.0}{99.9} & +0.9 & \covpair{98.6}{99.7} & +1.1 \\
L3  & \covpair{99.3}{100.0} & +0.7 & \covpair{99.0}{100.0} & +1.0 & \covpair{98.8}{99.8} & +1.0 & \covpair{98.5}{99.6} & +1.1 \\
L4  & \covpair{97.5}{99.8} & +2.3 & \covpair{95.2}{99.2} & +4.0 & \covpair{93.2}{97.9} & +4.7 & \covpair{91.1}{95.5} & +4.4 \\
L5  & \covpair{98.3}{99.9} & +1.6 & \covpair{97.4}{99.6} & +2.2 & \covpair{96.8}{99.2} & +2.4 & \covpair{96.0}{98.2} & +2.2 \\
L6  & \covpair{97.5}{99.7} & +2.2 & \covpair{96.5}{99.2} & +2.7 & \covpair{95.8}{98.6} & +2.8 & \covpair{95.0}{97.3} & +2.3 \\
L7  & \covpair{97.1}{99.7} & +2.6 & \covpair{95.9}{99.2} & +3.3 & \covpair{95.1}{98.3} & +3.2 & \covpair{94.1}{96.9} & +2.8 \\
L8  & \covpair{96.9}{99.8} & +2.9 & \covpair{95.7}{99.3} & +3.6 & \covpair{94.8}{98.4} & +3.6 & \covpair{93.6}{97.0} & +3.4 \\
L9  & \covpair{97.2}{99.8} & +2.6 & \covpair{96.1}{99.3} & +3.2 & \covpair{95.2}{98.5} & +3.3 & \covpair{94.2}{97.0} & +2.8 \\
L10 & \covpair{96.4}{99.6} & +3.2 & \covpair{94.5}{98.7} & +4.2 & \covpair{93.1}{97.5} & +4.4 & \covpair{91.4}{94.4} & +3.0 \\
L11 & \covpair{97.4}{99.7} & +2.3 & \covpair{96.1}{99.0} & +2.9 & \covpair{95.2}{98.1} & +2.9 & \covpair{94.1}{96.0} & +1.9 \\
L12 & \covpair{98.3}{99.9} & +1.6 & \covpair{97.7}{99.7} & +2.0 & \covpair{97.4}{99.3} & +1.9 & \covpair{96.9}{98.6} & +1.7 \\
L13 & \covpair{98.6}{100.0} & +1.4 & \covpair{98.0}{99.8} & +1.8 & \covpair{97.6}{99.5} & +1.9 & \covpair{96.9}{98.8} & +1.9 \\
L14 & \covpair{97.3}{99.7} & +2.4 & \covpair{95.5}{99.0} & +3.5 & \covpair{93.9}{97.8} & +3.9 & \covpair{91.9}{95.4} & +3.5 \\
L15 & \covpair{97.8}{99.8} & +2.0 & \covpair{97.0}{99.5} & +2.5 & \covpair{96.4}{99.0} & +2.6 & \covpair{95.7}{98.0} & +2.3 \\
L16 & \covpair{98.5}{99.9} & +1.4 & \covpair{97.8}{99.7} & +1.9 & \covpair{97.4}{99.4} & +2.0 & \covpair{96.8}{98.5} & +1.7 \\
L17 & \covpair{99.9}{100.0} & +0.1 & \covpair{99.9}{100.0} & +0.1 & \covpair{99.8}{100.0} & +0.2 & \covpair{99.7}{100.0} & +0.3 \\
L18 & \covpair{96.9}{99.7} & +2.8 & \covpair{95.1}{99.0} & +3.9 & \covpair{93.7}{97.9} & +4.2 & \covpair{92.1}{95.7} & +3.6 \\
L19 & \covpair{97.1}{99.8} & +2.7 & \covpair{95.5}{99.1} & +3.6 & \covpair{94.4}{98.2} & +3.8 & \covpair{93.2}{96.4} & +3.2 \\
L20 & \covpair{99.4}{100.0} & +0.6 & \covpair{98.5}{99.9} & +1.4 & \covpair{97.9}{99.6} & +1.7 & \covpair{97.1}{99.0} & +1.9 \\
\midrule
Mean & \covpair{97.8}{99.8} & +2.0 & \covpair{96.6}{99.4} & +2.8 & \covpair{95.7}{98.7} & +3.0 & \covpair{94.8}{97.3} & +2.5 \\
\bottomrule
\end{tabular}
\endgroup
\end{table}

\begin{table}[htbp]
\centering
\caption{\textbf{Top-$k$ coverage orders the layers almost as top-$p$ does, with L10 and L11
lowest.} Same layout and windows as Table~\ref{tab:cov-layer-g-p}, with top-$k$ coverage
(\%). Bold marks gains of at least 7 points.}
\label{tab:cov-layer-g-k}
\begingroup
\setlength{\tabcolsep}{5pt}
\setlength{\aboverulesep}{0pt}
\setlength{\belowrulesep}{0pt}
\renewcommand{\arraystretch}{1.1}
\footnotesize
\begin{tabular}{l *{4}{r@{\hspace{3pt}}l}}
\toprule
\textbf{Layer} & \multicolumn{2}{c}{$g{=}8$} & \multicolumn{2}{c}{$g{=}16$} & \multicolumn{2}{c}{$g{=}32$} & \multicolumn{2}{c}{$g{=}64$} \\
\midrule
\multicolumn{9}{l}{\textit{$c{=}2048$}} \\
L0  & \covpair{86.4}{95.7} & \textbf{+9.3} & \covpair{80.2}{89.4} & \textbf{+9.2} & \covpair{77.1}{83.8} & +6.7 & \covpair{75.0}{79.0} & +4.0 \\
L1  & \covpair{97.2}{99.7} & +2.5 & \covpair{95.8}{98.9} & +3.1 & \covpair{94.5}{97.5} & +3.0 & \covpair{93.4}{96.1} & +2.7 \\
L2  & \covpair{97.8}{99.8} & +2.0 & \covpair{96.6}{99.0} & +2.4 & \covpair{95.5}{97.9} & +2.4 & \covpair{94.4}{96.6} & +2.2 \\
L3  & \covpair{96.5}{99.5} & +3.0 & \covpair{95.2}{98.4} & +3.2 & \covpair{94.5}{97.2} & +2.7 & \covpair{93.5}{96.0} & +2.5 \\
L4  & \covpair{89.5}{96.1} & +6.6 & \covpair{83.1}{90.2} & \textbf{+7.1} & \covpair{78.6}{84.2} & +5.6 & \covpair{74.7}{79.4} & +4.7 \\
L5  & \covpair{92.3}{97.4} & +5.1 & \covpair{89.1}{94.1} & +5.0 & \covpair{87.3}{91.4} & +4.1 & \covpair{84.9}{88.4} & +3.5 \\
L6  & \covpair{90.1}{95.6} & +5.5 & \covpair{87.0}{91.9} & +4.9 & \covpair{85.0}{89.1} & +4.1 & \covpair{82.6}{86.0} & +3.4 \\
L7  & \covpair{89.4}{95.5} & +6.1 & \covpair{85.8}{91.3} & +5.5 & \covpair{83.6}{87.9} & +4.3 & \covpair{81.0}{84.4} & +3.4 \\
L8  & \covpair{89.7}{96.1} & +6.4 & \covpair{86.2}{92.1} & +5.9 & \covpair{83.8}{88.8} & +5.0 & \covpair{80.9}{85.0} & +4.1 \\
L9  & \covpair{89.9}{95.8} & +5.9 & \covpair{86.5}{91.9} & +5.4 & \covpair{83.7}{88.6} & +4.9 & \covpair{80.8}{84.4} & +3.6 \\
L10 & \covpair{86.6}{93.6} & \textbf{+7.0} & \covpair{81.0}{87.3} & +6.3 & \covpair{77.7}{82.6} & +4.9 & \covpair{74.0}{77.1} & +3.1 \\
L11 & \covpair{86.5}{93.2} & +6.7 & \covpair{81.7}{87.1} & +5.4 & \covpair{78.8}{82.4} & +3.6 & \covpair{75.7}{77.7} & +2.0 \\
L12 & \covpair{93.1}{97.6} & +4.5 & \covpair{90.9}{94.9} & +4.0 & \covpair{89.6}{92.7} & +3.1 & \covpair{87.7}{90.1} & +2.4 \\
L13 & \covpair{94.0}{98.5} & +4.5 & \covpair{91.5}{96.4} & +4.9 & \covpair{90.0}{94.1} & +4.1 & \covpair{88.2}{91.6} & +3.4 \\
L14 & \covpair{90.0}{95.4} & +5.4 & \covpair{84.8}{90.4} & +5.6 & \covpair{81.1}{85.5} & +4.4 & \covpair{77.3}{80.7} & +3.4 \\
L15 & \covpair{91.2}{96.4} & +5.2 & \covpair{88.3}{93.2} & +4.9 & \covpair{86.5}{90.3} & +3.8 & \covpair{84.2}{87.2} & +3.0 \\
L16 & \covpair{92.5}{97.4} & +4.9 & \covpair{89.8}{94.5} & +4.7 & \covpair{88.1}{91.9} & +3.8 & \covpair{86.1}{88.9} & +2.8 \\
L17 & \covpair{99.4}{100.0} & +0.6 & \covpair{98.8}{99.8} & +1.0 & \covpair{98.2}{99.5} & +1.3 & \covpair{97.4}{99.0} & +1.6 \\
L18 & \covpair{87.3}{94.6} & \textbf{+7.3} & \covpair{82.1}{88.7} & +6.6 & \covpair{78.8}{83.5} & +4.7 & \covpair{75.5}{79.1} & +3.6 \\
L19 & \covpair{87.9}{95.2} & \textbf{+7.3} & \covpair{83.2}{89.7} & +6.5 & \covpair{80.1}{85.1} & +5.0 & \covpair{77.2}{81.3} & +4.1 \\
L20 & \covpair{96.6}{99.4} & +2.8 & \covpair{94.0}{97.6} & +3.6 & \covpair{92.5}{95.6} & +3.1 & \covpair{90.6}{93.1} & +2.5 \\
\midrule
Mean & \covpair{91.6}{96.8} & +5.2 & \covpair{88.2}{93.2} & +5.0 & \covpair{85.9}{90.0} & +4.1 & \covpair{83.6}{86.7} & +3.1 \\
\midrule
\multicolumn{9}{l}{\textit{$c{=}4096$}} \\
L0  & \covpair{92.6}{99.5} & +6.9 & \covpair{88.0}{97.6} & \textbf{+9.6} & \covpair{85.4}{94.3} & \textbf{+8.9} & \covpair{83.4}{89.7} & +6.3 \\
L1  & \covpair{99.2}{100.0} & +0.8 & \covpair{98.6}{100.0} & +1.4 & \covpair{98.0}{99.8} & +1.8 & \covpair{97.4}{99.4} & +2.0 \\
L2  & \covpair{99.5}{100.0} & +0.5 & \covpair{99.0}{100.0} & +1.0 & \covpair{98.7}{99.9} & +1.2 & \covpair{98.2}{99.6} & +1.4 \\
L3  & \covpair{98.9}{100.0} & +1.1 & \covpair{98.3}{99.9} & +1.6 & \covpair{98.0}{99.7} & +1.7 & \covpair{97.6}{99.3} & +1.7 \\
L4  & \covpair{95.6}{99.6} & +4.0 & \covpair{91.8}{98.3} & +6.5 & \covpair{88.7}{95.7} & \textbf{+7.0} & \covpair{85.7}{91.8} & +6.1 \\
L5  & \covpair{97.0}{99.8} & +2.8 & \covpair{95.4}{99.2} & +3.8 & \covpair{94.3}{98.3} & +4.0 & \covpair{93.0}{96.5} & +3.5 \\
L6  & \covpair{95.8}{99.4} & +3.6 & \covpair{94.0}{98.4} & +4.4 & \covpair{92.8}{97.1} & +4.3 & \covpair{91.5}{95.0} & +3.5 \\
L7  & \covpair{95.4}{99.5} & +4.1 & \covpair{93.3}{98.4} & +5.1 & \covpair{92.0}{96.8} & +4.8 & \covpair{90.4}{94.3} & +3.9 \\
L8  & \covpair{95.2}{99.6} & +4.4 & \covpair{93.4}{98.7} & +5.3 & \covpair{92.0}{97.2} & +5.2 & \covpair{90.2}{94.9} & +4.7 \\
L9  & \covpair{95.2}{99.5} & +4.3 & \covpair{93.3}{98.4} & +5.1 & \covpair{91.7}{96.8} & +5.1 & \covpair{90.0}{94.0} & +4.0 \\
L10 & \covpair{93.7}{99.1} & +5.4 & \covpair{90.4}{97.0} & +6.6 & \covpair{88.4}{94.5} & +6.1 & \covpair{85.7}{89.6} & +3.9 \\
L11 & \covpair{93.9}{99.1} & +5.2 & \covpair{91.1}{97.1} & +6.0 & \covpair{89.2}{94.4} & +5.2 & \covpair{87.1}{90.3} & +3.2 \\
L12 & \covpair{97.0}{99.8} & +2.8 & \covpair{95.8}{99.2} & +3.4 & \covpair{95.2}{98.3} & +3.1 & \covpair{94.3}{96.9} & +2.6 \\
L13 & \covpair{97.5}{99.9} & +2.4 & \covpair{96.3}{99.6} & +3.3 & \covpair{95.5}{99.0} & +3.5 & \covpair{94.4}{97.7} & +3.3 \\
L14 & \covpair{95.8}{99.4} & +3.6 & \covpair{93.2}{98.2} & +5.0 & \covpair{90.9}{96.2} & +5.3 & \covpair{88.2}{92.7} & +4.5 \\
L15 & \covpair{96.1}{99.6} & +3.5 & \covpair{94.6}{98.8} & +4.2 & \covpair{93.5}{97.6} & +4.1 & \covpair{92.1}{95.6} & +3.5 \\
L16 & \covpair{96.6}{99.8} & +3.2 & \covpair{95.1}{99.1} & +4.0 & \covpair{94.3}{98.1} & +3.8 & \covpair{93.0}{96.1} & +3.1 \\
L17 & \covpair{99.9}{100.0} & +0.1 & \covpair{99.7}{100.0} & +0.3 & \covpair{99.5}{100.0} & +0.5 & \covpair{99.3}{99.9} & +0.6 \\
L18 & \covpair{94.4}{99.3} & +4.9 & \covpair{91.3}{97.7} & +6.4 & \covpair{89.1}{95.2} & +6.1 & \covpair{86.7}{91.4} & +4.7 \\
L19 & \covpair{94.8}{99.5} & +4.7 & \covpair{92.0}{98.1} & +6.1 & \covpair{90.0}{95.9} & +5.9 & \covpair{87.9}{92.7} & +4.8 \\
L20 & \covpair{99.1}{100.0} & +0.9 & \covpair{97.8}{99.8} & +2.0 & \covpair{97.1}{99.4} & +2.3 & \covpair{96.0}{98.5} & +2.5 \\
\midrule
Mean & \covpair{96.3}{99.6} & +3.3 & \covpair{94.4}{98.7} & +4.3 & \covpair{93.1}{97.3} & +4.2 & \covpair{91.5}{95.0} & +3.5 \\
\bottomrule
\end{tabular}
\endgroup
\end{table}

\begin{table}[htbp]
\centering
\caption{\textbf{Coverage falls with context length, and training gains most in the
longest contexts.} Top-$p$ coverage (\%) per layer at $g{=}16$ in the length buckets from
64K upward, step~0 $\to$ checkpoint and the gain, on 100 windows per bucket. Bold marks
gains of at least 5 points.}
\label{tab:cov-layer-len-p}
\begingroup
\setlength{\tabcolsep}{5pt}
\setlength{\aboverulesep}{0pt}
\setlength{\belowrulesep}{0pt}
\renewcommand{\arraystretch}{1.1}
\footnotesize
\begin{tabular}{l *{4}{r@{\hspace{3pt}}l}}
\toprule
\textbf{Layer} & \multicolumn{2}{c}{64K--128K} & \multicolumn{2}{c}{128K--256K} & \multicolumn{2}{c}{256K--512K} & \multicolumn{2}{c}{$>$512K} \\
\midrule
\multicolumn{9}{l}{\textit{$c{=}2048$}} \\
L0  & \covpair{86.5}{94.7} & \textbf{+8.2} & \covpair{79.6}{90.3} & \textbf{+10.7} & \covpair{73.0}{86.1} & \textbf{+13.1} & \covpair{72.2}{86.6} & \textbf{+14.4} \\
L1  & \covpair{96.9}{99.3} & +2.4 & \covpair{95.9}{98.8} & +2.9 & \covpair{95.4}{98.6} & +3.2 & \covpair{95.3}{98.6} & +3.3 \\
L2  & \covpair{97.9}{99.6} & +1.7 & \covpair{97.0}{99.1} & +2.1 & \covpair{96.4}{98.8} & +2.4 & \covpair{96.1}{98.7} & +2.6 \\
L3  & \covpair{97.4}{99.4} & +2.0 & \covpair{96.9}{99.0} & +2.1 & \covpair{96.1}{98.7} & +2.6 & \covpair{95.0}{98.1} & +3.1 \\
L4  & \covpair{91.2}{95.8} & +4.6 & \covpair{88.8}{94.2} & \textbf{+5.4} & \covpair{85.6}{92.6} & \textbf{+7.0} & \covpair{85.7}{92.2} & \textbf{+6.5} \\
L5  & \covpair{94.4}{97.5} & +3.1 & \covpair{93.4}{96.8} & +3.4 & \covpair{92.0}{95.9} & +3.9 & \covpair{90.0}{94.5} & +4.5 \\
L6  & \covpair{93.3}{96.7} & +3.4 & \covpair{92.1}{95.9} & +3.8 & \covpair{90.5}{94.5} & +4.0 & \covpair{86.5}{91.9} & \textbf{+5.4} \\
L7  & \covpair{92.4}{96.4} & +4.0 & \covpair{90.9}{95.4} & +4.5 & \covpair{88.9}{94.0} & \textbf{+5.1} & \covpair{85.5}{91.7} & \textbf{+6.2} \\
L8  & \covpair{92.0}{96.2} & +4.2 & \covpair{90.3}{95.3} & \textbf{+5.0} & \covpair{88.5}{94.2} & \textbf{+5.7} & \covpair{84.9}{91.7} & \textbf{+6.8} \\
L9  & \covpair{93.1}{97.1} & +4.0 & \covpair{92.4}{96.6} & +4.2 & \covpair{89.9}{95.0} & \textbf{+5.1} & \covpair{86.5}{92.7} & \textbf{+6.2} \\
L10 & \covpair{89.9}{95.3} & \textbf{+5.4} & \covpair{89.0}{94.4} & \textbf{+5.4} & \covpair{84.8}{91.6} & \textbf{+6.8} & \covpair{83.1}{90.6} & \textbf{+7.5} \\
L11 & \covpair{92.8}{96.2} & +3.4 & \covpair{91.6}{95.3} & +3.7 & \covpair{88.9}{93.2} & +4.3 & \covpair{87.1}{92.3} & \textbf{+5.2} \\
L12 & \covpair{95.3}{98.0} & +2.7 & \covpair{95.6}{98.1} & +2.5 & \covpair{94.1}{97.2} & +3.1 & \covpair{91.3}{95.5} & +4.2 \\
L13 & \covpair{95.8}{98.4} & +2.6 & \covpair{94.9}{98.0} & +3.1 & \covpair{94.7}{98.0} & +3.3 & \covpair{92.4}{96.5} & +4.1 \\
L14 & \covpair{90.7}{95.1} & +4.4 & \covpair{88.4}{93.5} & \textbf{+5.1} & \covpair{87.1}{92.5} & \textbf{+5.4} & \covpair{85.4}{91.7} & \textbf{+6.3} \\
L15 & \covpair{94.1}{97.4} & +3.3 & \covpair{93.7}{97.1} & +3.4 & \covpair{92.1}{96.1} & +4.0 & \covpair{90.1}{95.1} & \textbf{+5.0} \\
L16 & \covpair{96.2}{98.5} & +2.3 & \covpair{95.4}{98.1} & +2.7 & \covpair{93.8}{97.3} & +3.5 & \covpair{92.5}{96.4} & +3.9 \\
L17 & \covpair{99.5}{99.9} & +0.4 & \covpair{99.3}{99.9} & +0.6 & \covpair{99.1}{99.9} & +0.8 & \covpair{99.1}{99.8} & +0.7 \\
L18 & \covpair{91.0}{95.7} & +4.7 & \covpair{88.6}{94.3} & \textbf{+5.7} & \covpair{86.4}{92.8} & \textbf{+6.4} & \covpair{84.4}{91.8} & \textbf{+7.4} \\
L19 & \covpair{92.0}{96.4} & +4.4 & \covpair{90.0}{95.2} & \textbf{+5.2} & \covpair{87.3}{93.4} & \textbf{+6.1} & \covpair{83.9}{90.9} & \textbf{+7.0} \\
L20 & \covpair{96.7}{99.0} & +2.3 & \covpair{95.5}{98.2} & +2.7 & \covpair{93.9}{97.4} & +3.5 & \covpair{92.6}{96.6} & +4.0 \\
\midrule
Mean & \covpair{93.8}{97.3} & +3.5 & \covpair{92.3}{96.4} & +4.1 & \covpair{90.4}{95.1} & +4.7 & \covpair{88.6}{94.0} & \textbf{+5.4} \\
\midrule
\multicolumn{9}{l}{\textit{$c{=}4096$}} \\
L0  & \covpair{93.1}{99.5} & \textbf{+6.4} & \covpair{87.2}{98.2} & \textbf{+11.0} & \covpair{81.0}{96.1} & \textbf{+15.1} & \covpair{80.2}{96.0} & \textbf{+15.8} \\
L1  & \covpair{99.1}{100.0} & +0.9 & \covpair{98.5}{100.0} & +1.5 & \covpair{98.1}{99.9} & +1.8 & \covpair{98.2}{99.9} & +1.7 \\
L2  & \covpair{99.5}{100.0} & +0.5 & \covpair{99.1}{100.0} & +0.9 & \covpair{98.7}{100.0} & +1.3 & \covpair{98.7}{99.9} & +1.2 \\
L3  & \covpair{99.2}{100.0} & +0.8 & \covpair{98.8}{100.0} & +1.2 & \covpair{98.4}{99.9} & +1.5 & \covpair{97.8}{99.9} & +2.1 \\
L4  & \covpair{96.3}{99.6} & +3.3 & \covpair{94.3}{99.1} & +4.8 & \covpair{91.6}{98.4} & \textbf{+6.8} & \covpair{91.7}{98.1} & \textbf{+6.4} \\
L5  & \covpair{97.8}{99.8} & +2.0 & \covpair{97.1}{99.6} & +2.5 & \covpair{96.0}{99.3} & +3.3 & \covpair{94.7}{99.0} & +4.3 \\
L6  & \covpair{97.1}{99.6} & +2.5 & \covpair{96.2}{99.3} & +3.1 & \covpair{94.9}{98.6} & +3.7 & \covpair{92.5}{97.8} & \textbf{+5.3} \\
L7  & \covpair{96.5}{99.5} & +3.0 & \covpair{95.4}{99.2} & +3.8 & \covpair{93.9}{98.6} & +4.7 & \covpair{91.6}{97.8} & \textbf{+6.2} \\
L8  & \covpair{96.4}{99.6} & +3.2 & \covpair{95.1}{99.3} & +4.2 & \covpair{93.6}{98.9} & \textbf{+5.3} & \covpair{91.2}{98.0} & \textbf{+6.8} \\
L9  & \covpair{96.7}{99.6} & +2.9 & \covpair{96.1}{99.4} & +3.3 & \covpair{94.2}{98.8} & +4.6 & \covpair{91.8}{98.0} & \textbf{+6.2} \\
L10 & \covpair{95.2}{99.3} & +4.1 & \covpair{94.4}{98.9} & +4.5 & \covpair{90.9}{97.6} & \textbf{+6.7} & \covpair{89.5}{96.9} & \textbf{+7.4} \\
L11 & \covpair{96.8}{99.4} & +2.6 & \covpair{95.9}{99.1} & +3.2 & \covpair{93.7}{98.2} & +4.5 & \covpair{92.3}{97.6} & \textbf{+5.3} \\
L12 & \covpair{97.7}{99.7} & +2.0 & \covpair{97.9}{99.8} & +1.9 & \covpair{96.9}{99.5} & +2.6 & \covpair{95.1}{99.1} & +4.0 \\
L13 & \covpair{98.3}{99.9} & +1.6 & \covpair{97.6}{99.8} & +2.2 & \covpair{97.3}{99.8} & +2.5 & \covpair{96.0}{99.4} & +3.4 \\
L14 & \covpair{96.1}{99.4} & +3.3 & \covpair{94.6}{98.9} & +4.3 & \covpair{93.2}{98.1} & +4.9 & \covpair{91.9}{97.9} & \textbf{+6.0} \\
L15 & \covpair{97.3}{99.6} & +2.3 & \covpair{96.8}{99.5} & +2.7 & \covpair{95.8}{99.2} & +3.4 & \covpair{94.2}{98.9} & +4.7 \\
L16 & \covpair{98.2}{99.8} & +1.6 & \covpair{97.7}{99.7} & +2.0 & \covpair{96.5}{99.5} & +3.0 & \covpair{95.5}{99.2} & +3.7 \\
L17 & \covpair{99.9}{100.0} & +0.1 & \covpair{99.8}{100.0} & +0.2 & \covpair{99.7}{100.0} & +0.3 & \covpair{99.8}{100.0} & +0.2 \\
L18 & \covpair{96.1}{99.4} & +3.3 & \covpair{94.2}{99.0} & +4.8 & \covpair{92.1}{98.3} & \textbf{+6.2} & \covpair{90.6}{97.8} & \textbf{+7.2} \\
L19 & \covpair{96.6}{99.6} & +3.0 & \covpair{95.1}{99.3} & +4.2 & \covpair{92.9}{98.6} & \textbf{+5.7} & \covpair{90.5}{97.6} & \textbf{+7.1} \\
L20 & \covpair{99.1}{100.0} & +0.9 & \covpair{98.4}{99.9} & +1.5 & \covpair{97.3}{99.8} & +2.5 & \covpair{96.6}{99.7} & +3.1 \\
\midrule
Mean & \covpair{97.3}{99.7} & +2.4 & \covpair{96.2}{99.4} & +3.2 & \covpair{94.6}{98.9} & +4.3 & \covpair{93.3}{98.5} & \textbf{+5.2} \\
\bottomrule
\end{tabular}
\endgroup
\end{table}

\begin{table}[htbp]
\centering
\caption{\textbf{Top-$k$ coverage falls faster with length than top-$p$, and its training
gain grows with length too.} Same layout and windows as Table~\ref{tab:cov-layer-len-p},
with top-$k$ coverage (\%). Bold marks gains of at least 7 points.}
\label{tab:cov-layer-len-k}
\begingroup
\setlength{\tabcolsep}{5pt}
\setlength{\aboverulesep}{0pt}
\setlength{\belowrulesep}{0pt}
\renewcommand{\arraystretch}{1.1}
\footnotesize
\begin{tabular}{l *{4}{r@{\hspace{3pt}}l}}
\toprule
\textbf{Layer} & \multicolumn{2}{c}{64K--128K} & \multicolumn{2}{c}{128K--256K} & \multicolumn{2}{c}{256K--512K} & \multicolumn{2}{c}{$>$512K} \\
\midrule
\multicolumn{9}{l}{\textit{$c{=}2048$}} \\
L0  & \covpair{83.6}{92.0} & \textbf{+8.4} & \covpair{76.8}{86.7} & \textbf{+9.9} & \covpair{70.1}{81.8} & \textbf{+11.7} & \covpair{68.1}{81.9} & \textbf{+13.8} \\
L1  & \covpair{96.1}{99.1} & +3.0 & \covpair{94.9}{98.4} & +3.5 & \covpair{94.3}{98.2} & +3.9 & \covpair{94.2}{98.2} & +4.0 \\
L2  & \covpair{97.0}{99.4} & +2.4 & \covpair{95.9}{98.7} & +2.8 & \covpair{95.1}{98.3} & +3.2 & \covpair{94.8}{98.2} & +3.4 \\
L3  & \covpair{95.5}{98.8} & +3.3 & \covpair{94.7}{98.2} & +3.5 & \covpair{93.5}{97.7} & +4.2 & \covpair{92.1}{96.6} & +4.5 \\
L4  & \covpair{84.4}{91.1} & +6.7 & \covpair{80.9}{88.6} & \textbf{+7.7} & \covpair{76.6}{85.7} & \textbf{+9.1} & \covpair{76.0}{84.8} & \textbf{+8.8} \\
L5  & \covpair{89.5}{94.6} & +5.1 & \covpair{87.7}{93.1} & +5.4 & \covpair{85.4}{91.5} & +6.1 & \covpair{82.9}{89.4} & +6.5 \\
L6  & \covpair{88.2}{92.9} & +4.7 & \covpair{85.9}{91.3} & +5.4 & \covpair{83.4}{89.0} & +5.6 & \covpair{77.9}{84.7} & +6.8 \\
L7  & \covpair{86.8}{92.0} & +5.2 & \covpair{84.2}{90.3} & +6.1 & \covpair{81.5}{88.1} & +6.6 & \covpair{76.9}{84.1} & \textbf{+7.2} \\
L8  & \covpair{87.1}{92.6} & +5.5 & \covpair{84.6}{91.2} & +6.6 & \covpair{82.1}{89.6} & \textbf{+7.5} & \covpair{77.4}{85.4} & \textbf{+8.0} \\
L9  & \covpair{87.5}{92.6} & +5.1 & \covpair{85.6}{91.6} & +6.0 & \covpair{82.4}{89.1} & +6.7 & \covpair{77.4}{84.9} & \textbf{+7.5} \\
L10 & \covpair{82.0}{88.1} & +6.1 & \covpair{79.9}{86.8} & +6.9 & \covpair{74.8}{82.4} & \textbf{+7.6} & \covpair{71.1}{79.5} & \textbf{+8.4} \\
L11 & \covpair{82.6}{87.8} & +5.2 & \covpair{80.3}{86.3} & +6.0 & \covpair{76.0}{82.3} & +6.3 & \covpair{71.9}{79.0} & \textbf{+7.1} \\
L12 & \covpair{91.2}{95.0} & +3.8 & \covpair{91.3}{95.3} & +4.0 & \covpair{89.2}{93.7} & +4.5 & \covpair{84.2}{90.1} & +5.9 \\
L13 & \covpair{92.0}{96.6} & +4.6 & \covpair{90.4}{95.8} & +5.4 & \covpair{90.2}{95.8} & +5.6 & \covpair{86.5}{93.2} & +6.7 \\
L14 & \covpair{85.6}{91.0} & +5.4 & \covpair{82.7}{88.8} & +6.1 & \covpair{81.3}{87.5} & +6.2 & \covpair{77.8}{85.1} & \textbf{+7.3} \\
L15 & \covpair{88.4}{93.1} & +4.7 & \covpair{87.6}{92.7} & +5.1 & \covpair{85.7}{91.4} & +5.7 & \covpair{82.4}{88.8} & +6.4 \\
L16 & \covpair{90.5}{94.9} & +4.4 & \covpair{89.0}{94.0} & +5.0 & \covpair{87.0}{92.6} & +5.6 & \covpair{83.7}{90.3} & +6.6 \\
L17 & \covpair{98.9}{99.9} & +1.0 & \covpair{98.6}{99.8} & +1.2 & \covpair{98.2}{99.7} & +1.5 & \covpair{98.0}{99.5} & +1.5 \\
L18 & \covpair{83.3}{89.7} & +6.4 & \covpair{79.5}{87.1} & \textbf{+7.6} & \covpair{76.3}{84.1} & \textbf{+7.8} & \covpair{73.3}{82.1} & \textbf{+8.8} \\
L19 & \covpair{84.4}{90.8} & +6.4 & \covpair{81.2}{88.8} & \textbf{+7.6} & \covpair{77.4}{85.4} & \textbf{+8.0} & \covpair{73.5}{81.5} & \textbf{+8.0} \\
L20 & \covpair{95.1}{98.3} & +3.2 & \covpair{93.3}{97.1} & +3.8 & \covpair{91.2}{96.1} & +4.9 & \covpair{89.8}{95.1} & +5.3 \\
\midrule
Mean & \covpair{89.0}{93.8} & +4.8 & \covpair{86.9}{92.4} & +5.5 & \covpair{84.4}{90.5} & +6.1 & \covpair{81.4}{88.2} & +6.8 \\
\midrule
\multicolumn{9}{l}{\textit{$c{=}4096$}} \\
L0  & \covpair{91.7}{99.2} & \textbf{+7.5} & \covpair{85.5}{97.5} & \textbf{+12.0} & \covpair{79.0}{94.8} & \textbf{+15.8} & \covpair{77.1}{94.6} & \textbf{+17.5} \\
L1  & \covpair{98.9}{100.0} & +1.1 & \covpair{98.2}{99.9} & +1.7 & \covpair{97.7}{99.9} & +2.2 & \covpair{97.7}{99.9} & +2.2 \\
L2  & \covpair{99.3}{100.0} & +0.7 & \covpair{98.8}{100.0} & +1.2 & \covpair{98.3}{100.0} & +1.7 & \covpair{98.3}{99.9} & +1.6 \\
L3  & \covpair{98.6}{100.0} & +1.4 & \covpair{98.1}{99.9} & +1.8 & \covpair{97.5}{99.9} & +2.4 & \covpair{96.6}{99.8} & +3.2 \\
L4  & \covpair{93.5}{99.0} & +5.5 & \covpair{90.3}{98.2} & \textbf{+7.9} & \covpair{86.2}{96.9} & \textbf{+10.7} & \covpair{86.0}{96.2} & \textbf{+10.2} \\
L5  & \covpair{96.0}{99.5} & +3.5 & \covpair{94.6}{99.2} & +4.6 & \covpair{92.8}{98.6} & +5.8 & \covpair{91.1}{98.0} & +6.9 \\
L6  & \covpair{95.2}{99.1} & +3.9 & \covpair{93.4}{98.4} & +5.0 & \covpair{91.2}{97.2} & +6.0 & \covpair{87.7}{95.7} & \textbf{+8.0} \\
L7  & \covpair{94.3}{99.0} & +4.7 & \covpair{92.2}{98.4} & +6.2 & \covpair{90.1}{97.3} & \textbf{+7.2} & \covpair{86.8}{95.9} & \textbf{+9.1} \\
L8  & \covpair{94.5}{99.2} & +4.7 & \covpair{92.3}{98.7} & +6.4 & \covpair{90.3}{97.9} & \textbf{+7.6} & \covpair{86.9}{96.5} & \textbf{+9.6} \\
L9  & \covpair{94.3}{98.9} & +4.6 & \covpair{92.9}{98.5} & +5.6 & \covpair{90.2}{97.5} & \textbf{+7.3} & \covpair{86.5}{95.8} & \textbf{+9.3} \\
L10 & \covpair{91.7}{97.9} & +6.2 & \covpair{89.7}{97.3} & \textbf{+7.6} & \covpair{85.2}{94.8} & \textbf{+9.6} & \covpair{82.0}{93.1} & \textbf{+11.1} \\
L11 & \covpair{92.3}{97.9} & +5.6 & \covpair{90.4}{97.2} & +6.8 & \covpair{86.5}{95.0} & \textbf{+8.5} & \covpair{83.0}{93.0} & \textbf{+10.0} \\
L12 & \covpair{96.0}{99.2} & +3.2 & \covpair{96.0}{99.4} & +3.4 & \covpair{94.5}{98.9} & +4.4 & \covpair{91.3}{98.0} & +6.7 \\
L13 & \covpair{96.9}{99.8} & +2.9 & \covpair{95.6}{99.6} & +4.0 & \covpair{95.1}{99.5} & +4.4 & \covpair{92.9}{98.9} & +6.0 \\
L14 & \covpair{94.1}{98.8} & +4.7 & \covpair{91.9}{98.0} & +6.1 & \covpair{90.2}{96.9} & +6.7 & \covpair{87.6}{96.1} & \textbf{+8.5} \\
L15 & \covpair{94.9}{99.0} & +4.1 & \covpair{94.0}{98.8} & +4.8 & \covpair{92.4}{98.2} & +5.8 & \covpair{89.7}{97.3} & \textbf{+7.6} \\
L16 & \covpair{95.8}{99.3} & +3.5 & \covpair{94.6}{99.1} & +4.5 & \covpair{92.9}{98.6} & +5.7 & \covpair{90.4}{97.7} & \textbf{+7.3} \\
L17 & \covpair{99.8}{100.0} & +0.2 & \covpair{99.7}{100.0} & +0.3 & \covpair{99.4}{100.0} & +0.6 & \covpair{99.5}{100.0} & +0.5 \\
L18 & \covpair{92.9}{98.6} & +5.7 & \covpair{89.7}{97.6} & \textbf{+7.9} & \covpair{86.4}{95.9} & \textbf{+9.5} & \covpair{83.9}{94.9} & \textbf{+11.0} \\
L19 & \covpair{93.6}{98.9} & +5.3 & \covpair{90.9}{98.2} & \textbf{+7.3} & \covpair{87.4}{96.7} & \textbf{+9.3} & \covpair{84.3}{94.8} & \textbf{+10.5} \\
L20 & \covpair{98.6}{99.9} & +1.3 & \covpair{97.6}{99.8} & +2.2 & \covpair{96.2}{99.7} & +3.5 & \covpair{95.4}{99.5} & +4.1 \\
\midrule
Mean & \covpair{95.4}{99.2} & +3.8 & \covpair{93.6}{98.8} & +5.2 & \covpair{91.4}{97.8} & +6.4 & \covpair{89.3}{96.9} & \textbf{+7.6} \\
\bottomrule
\end{tabular}
\endgroup
\end{table}

\end{document}